\ifdefined\XeTeXversion
\AddToHook{class/article/after}{\RequirePackage{xeCJK}\setCJKmainfont[BoldFont=FandolSong-Bold.otf]{FandolSong-Regular.otf}\setCJKsansfont[BoldFont=FandolHei-Bold.otf]{FandolHei-Regular.otf}\setCJKmonofont{FandolFang-Regular.otf}}\AddToHook{begindocument/before}{\setmainfont[Extension=.otf,UprightFont=*-regular,BoldFont=*-bold,ItalicFont=*-italic,BoldItalicFont=*-bolditalic]{texgyretermes}\setsansfont[Extension=.otf,UprightFont=*-regular,BoldFont=*-bold,ItalicFont=*-italic,BoldItalicFont=*-bolditalic]{texgyreheros}\setmonofont[Extension=.otf,UprightFont=*-regular,BoldFont=*-bold,ItalicFont=*-italic,BoldItalicFont=*-bolditalic]{texgyrecursor}}
\fi

\documentclass[10pt,twocolumn,letterpaper]{article}

\usepackage[pagenumbers]{cvpr} 
\usepackage{booktabs} 
\usepackage{threeparttable}

\usepackage{amsmath,amssymb}
\usepackage{booktabs}
\usepackage{placeins}
\definecolor{paleblue}{HTML}{AACCEE}
\definecolor{draftink}{HTML}{293749}
\newcommand{\student}{p_{\theta}}
\newcommand{\teacher}{p_T}
\newcommand{\KL}{D_{\mathrm{KL}}}

\newcommand{\poolsd}[2]{#1\nobreak\hspace{0.12em}{\scriptsize\ensuremath{\pm}#2}}

\definecolor{cvprblue}{rgb}{0.21,0.49,0.74}
\usepackage[pagebackref,breaklinks,colorlinks,allcolors=cvprblue]{hyperref}

\def\confName{CVPR}
\def\confYear{2027}

\title{Teaching through Trajectories: Shaping Student Reasoning\\ with On-Policy Distillation}
\DeclareRobustCommand{\equalcontributionnote}{%
    \begin{tabular}[t]{@{}l@{}}
      Equal contribution.\quad
      \textsuperscript{\textdagger}Work done during an internship at Meituan.\\
      \href{mailto:liyayuan@smail.nju.edu.cn}{\texttt{liyayuan@smail.nju.edu.cn}}\\
      \href{mailto:shiminchen1996@163.com}{\texttt{shiminchen1996@163.com}}\\
      Corresponding author. \href{mailto:syh@nju.edu.cn}{\texttt{syh@nju.edu.cn}}
    \end{tabular}%
}
\author{%
  Yayuan Li\textsuperscript{1,2,}\thanks{\equalcontributionnote}%
    \textsuperscript{\phantom{\textasteriskcentered},\,\textdagger}\quad
  Shimin Chen\textsuperscript{2,}\footnotemark[1]\quad
  Limeng Qiao\textsuperscript{2}\quad
  Guanglu Wan\textsuperscript{2}\quad
  Yinghuan Shi\textsuperscript{1}\\
  \textsuperscript{1}Nanjing University\qquad
  \textsuperscript{2}Meituan Inc.%
}

\begin{document}
\maketitle
\begin{abstract}
On-policy distillation (OPD) provides teacher supervision only at
contexts visited by training trajectories. Default student rollouts may
therefore offer limited practice of useful behaviors or insufficient
exposure to contexts for correction. We systematically study how
actively shaping different student trajectories changes these learning
opportunities and what students ultimately learn from them.
We introduce three strategies for shaping student trajectories in OPD:
Concise prompting, Visual Recall, and disagreement-guided sampling (DGS).
Our analysis identifies two complementary roles of trajectories:
eliciting behaviors for supervised practice and exposing contexts for
corrective supervision. We show through theoretical analysis and
experiments how cue-conditioned supervision can reinforce student
behavior without the cue. Building on these findings, we introduce
RollCraft, a plug-and-play framework for designing and composing
trajectory-generation strategies. It adapts to different models. Experiments across
text and visual reasoning benchmarks, different teacher models, and
multiple distillation schemes demonstrate consistent gains in average
performance in the evaluated OPD and on-policy self-distillation
settings. 
\end{abstract}

\section{Introduction}
\label{sec:intro}

On-policy distillation (OPD) trains a student on its own reasoning
trajectories using teacher supervision at each prefix~\cite{agarwal2024gkd,zhang2026prefixopd,wang2026dropd}. A direct derivation, a visual revisit, and a continuation after an error expose different reasoning contexts to the teacher. Trajectory generation therefore shapes the student's learning
opportunities: which behaviors are practiced and which contexts receive teacher feedback. Prior work develops distillation objectives and token-weighting
strategies~\cite{gu2024minillm,ko2025distillm2,xu2026tip}. Existing trajectory methods refine student rollouts under teacher guidance~\cite{jiang2026trd} or move the rollout distribution toward
teacher-supported states~\cite{chen2026mpopd,chen2026cord}. We systematically study \textbf{how actively shaping different student trajectories changes learning opportunities in OPD and what students ultimately learn from them}, to guide
\emph{the design and composition of trajectory-generation mechanisms for more effective OPD}.

\begin{figure}[t]
\centering
\includegraphics[width=\columnwidth]{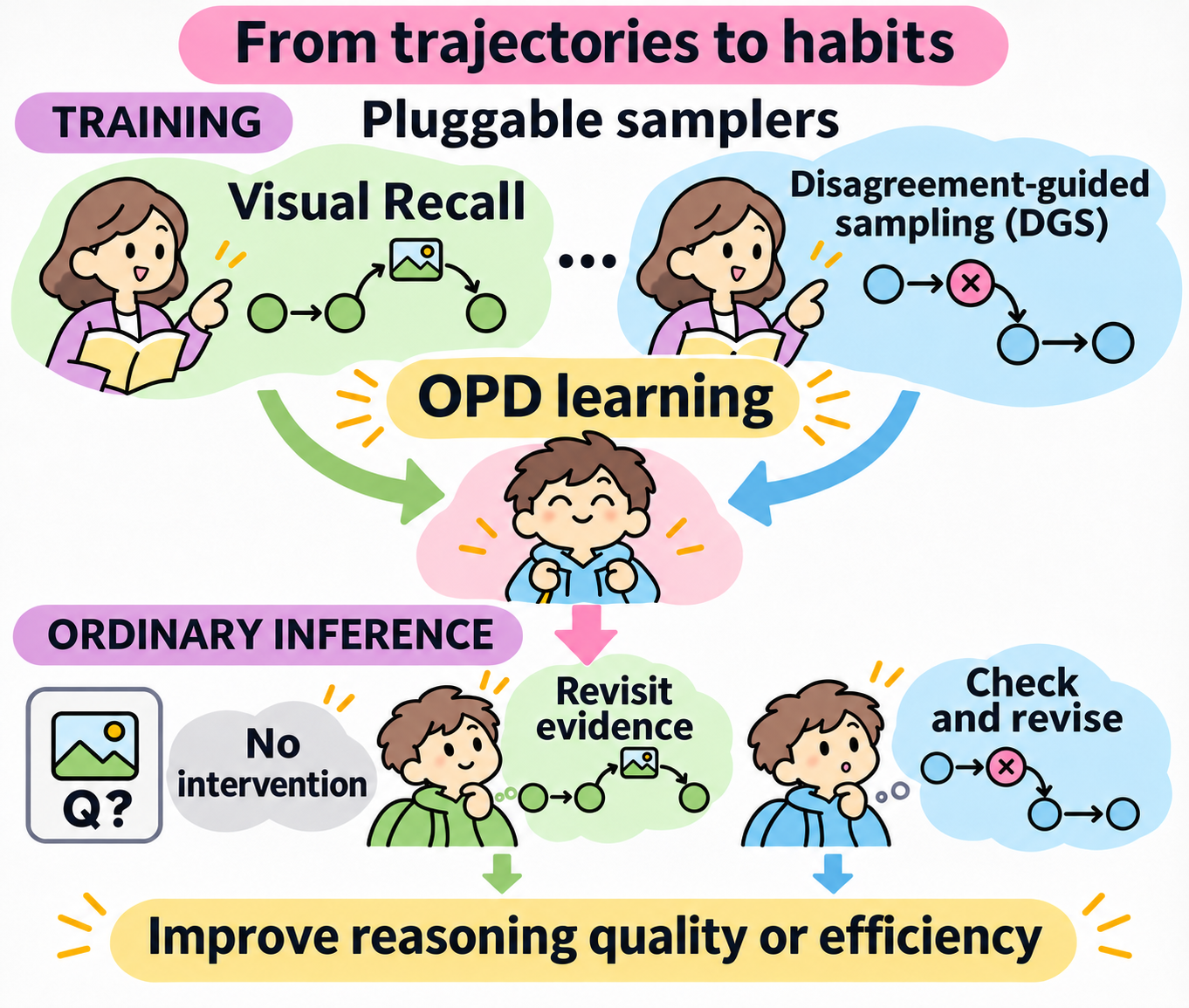}
\caption{\textbf{From trajectories to general reasoning.}
Visual Recall and DGS illustrate pluggable samplers for shaping
student trajectories during OPD. Behaviors encouraged during training
can persist under ordinary inference without additional prompts or
sampling interventions. Different samplers target reasoning quality
or output efficiency. For example, the error-marked DGS paths
illustrate opportunities for self-checking and revision}
\label{fig:preferences}
\label{fig:local_evidence}
\label{fig:opportunities}
\vspace{-6pt}
\end{figure}

Our study identifies two complementary, non-exhaustive roles of training
trajectories: \emph{eliciting behaviors for supervised practice} and
\emph{exposing contexts for corrective supervision}.
Concise prompting encourages essential derivations with brief
explanations, while Visual Recall inserts a cue to revisit image
conditions. Disagreement-guided sampling (DGS) boosts student-supported
tokens that the teacher relatively disfavors, exposing potential mistakes
and their continuations. The teacher then supervises the resulting prefixes, creating opportunities for the student to learn from these potential errors.

We find that \textbf{trajectory design can improve reasoning
performance and shape reasoning preferences}, which describe
how students tend to express or carry out solutions. These preferences can persist under ordinary prompts after the training interventions are removed. A shared-parameter
model illustrates how supervision on cued trajectories can reinforce the
same behavior without the cue. Empirically, Visual Recall increases explicit
image revisits in the audited setting, while Concise enables correct answers
with more concise outputs and fewer tokens. For DGS, we test whether exposing more errors during training helps the student learn to correct them.

To combine strategies with different learning effects and generation costs,
we introduce \textbf{RollCraft}, a plug-and-play framework for designing and
composing student trajectory-generation mechanisms. RollCraft pairs DGS with Visual Recall for multimodal OPD, while Concise generation can be mixed into training to
control output length. It modifies rollout generation while retaining the original supervision scheme and distillation objective, enabling integration
with different OPD methods and on-policy self-distillation
(OPSD)~\cite{zhao2026opsd}.

Experiments with different teacher models and three OPD schemes demonstrate
\textbf{consistent performance gains across the evaluated settings}.
We further examine OPSD, component effects, and the accuracy--length
trade-offs of Concise sampling. The main evaluations use the original task prompts, without
the additional instructions, inserted cues, or sampling interventions used during training.

Our contributions are:
\begin{itemize}
\item \textbf{A systematic study of student trajectory design for OPD.}
To our knowledge, we present the first systematic study of how different
student trajectories shape learning opportunities in OPD and what students
ultimately learn from them. We introduce Concise prompting, Visual Recall,
and DGS as three trajectory-generation strategies covering prompt-based
guidance, intermediate cue insertion, and disagreement-guided sampling.
We link these strategies to available supervision, acquired reasoning
behaviors, and task performance.


\item \textbf{Theoretical and empirical analysis of behavioral transfer.}
We analyze behavioral transfer using a shared-parameter model and show empirically that behaviors elicited during training can persist under ordinary evaluation prompts after interventions are removed.

\item \textbf{RollCraft for effective and modular distillation.}
We introduce RollCraft, a plug-and-play framework for designing
and composing student trajectory-generation mechanisms. We demonstrate performance gains across text and visual benchmarks and teacher scales,
and characterize component effects and response-length trade-offs.
Its modular design supports efficient integration with different models.
\end{itemize}



\section{Related Work}
\label{sec:related}

\paragraph{On-policy distillation.}
GKD~\cite{agarwal2024gkd} supervises student-generated sequences to reduce training-inference mismatch. MiniLLM~\cite{gu2024minillm} studies reverse-KL distillation,
while DistiLLM~\cite{ko2024distillm} combines skew-KL objectives with adaptive off-policy reuse of student outputs.
TIP~\cite{xu2026tip}, teachability-aware OPD~\cite{wang2026teachability}, and DIAL-OPD~\cite{zhao2026dial} allocate token supervision
using uncertainty and disagreement, support compatibility, and probability
scale. Lightning OPD~2.0~\cite{wu2026lightning} removes recurring style-related bias from
teacher-reference disagreement. OPSD~\cite{zhao2026opsd} uses a privileged-context-conditioned self-teacher to supervise student rollouts.

\paragraph{Studies on trajectories.}
TRD~\cite{jiang2026trd} revises problematic student prefixes before
distillation. MPOPD~\cite{chen2026mpopd} approximates a student-teacher
geometric mixture for rollouts, while CoRD~\cite{chen2026cord} samples such a mixture
through maximal coupling. Relay-OPD~\cite{xu2026relay} temporarily hands generation to the teacher before returning control to the student; TISD~\cite{lee2026tisd} forces a teacher-selected branch and regenerates the suffix with the student.
These methods use teacher guidance to revise or redirect training
trajectories, aiming to improve the reliability or coverage of
distillation supervision. NP-OPD~\cite{hwang2026npopd} adds weaker-policy rollouts to strengthen signals that move the student away from the negative policy.
Piskorz et al.~\cite{piskorz2026dynamics} examine the transfer of teacher-induced Spanish-language preferences to students. To our knowledge, existing work has not systematically examined how actively shaping different student trajectories creates learning
opportunities in OPD and what students ultimately learn from them.
We address this question to guide trajectory-generation design and composition for more effective OPD.

\paragraph{Visual reasoning distillation.}
VOLD~\cite{bousselham2026vold} combines OPD with RL to transfer reasoning from text-only
teachers to vision-language students. 
VA-OPD~\cite{liu2026vaopd} weights supervision using visual dependence, while FP-OPD~\cite{xue2026fpopd} projects teacher corrections onto locally realizable visual directions. 
our Visual Recall inserts an intermediate cue to elicit image revisits and tests their retention under ordinary prompts. 
RollCraft achieves consistent performance gains across the evaluated multimodal benchmarks and OPD methods.


\begin{figure*}[t]
\centering
\includegraphics[width=\textwidth]{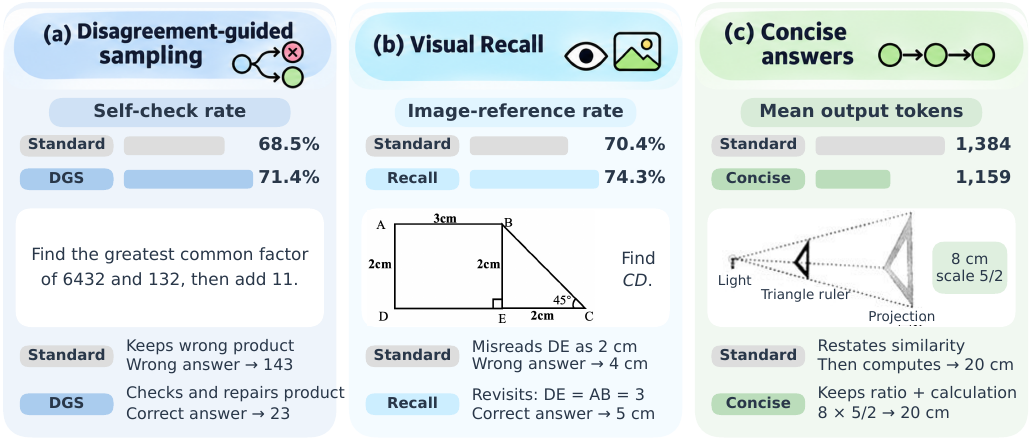}
\caption{\textbf{Behavior after training with different trajectories.} Standard denotes OPD with reverse-KL supervision and ordinary trajectory sampling. Metrics use responses from WeMath, MathVerse, and MMK12-Math under standard inference prompts without added cues. Case summaries correspond to the response excerpts in the text.}
\label{fig:behavior_cases}
\end{figure*}

\section{How Trajectories Shape Student Behavior}
\label{sec:analysis}
\definecolor{caseerrorink}{HTML}{993333}
\definecolor{caseerrorbg}{HTML}{F6E1E1}
\definecolor{casecheckink}{HTML}{855411}
\definecolor{casecheckbg}{HTML}{FFF0C7}
\definecolor{casereviseink}{HTML}{24634B}
\definecolor{caserevisebg}{HTML}{E1F0E7}
\definecolor{casewordink}{HTML}{315F86}
\definecolor{casewordbg}{HTML}{E1EDF6}
\newcommand{\caseerror}[1]{\begingroup\setlength{\fboxsep}{1.2pt}\colorbox{caseerrorbg}{\textcolor{caseerrorink}{#1}}\endgroup}
\newcommand{\casecheck}[1]{\begingroup\setlength{\fboxsep}{1.2pt}\colorbox{casecheckbg}{\textcolor{casecheckink}{\textbf{#1}}}\endgroup}
\newcommand{\caserevise}[1]{\begingroup\setlength{\fboxsep}{1.2pt}\colorbox{caserevisebg}{\textcolor{casereviseink}{#1}}\endgroup}
\newcommand{\caseword}[1]{\begingroup\setlength{\fboxsep}{1.2pt}\colorbox{casewordbg}{\textcolor{casewordink}{#1}}\endgroup}
\newcommand{\casecompare}[4]{%
  \par\smallskip\noindent\begingroup
  \setlength{\fboxsep}{5pt}\setlength{\fboxrule}{0.4pt}%
  \fcolorbox{black!20}{black!2}{%
    \parbox{\dimexpr\linewidth-2\fboxsep-2\fboxrule\relax}{%
      \small #1\par\smallskip\hrule\smallskip
      \renewcommand{\arraystretch}{1.1}%
      \begin{tabular}{@{}p{0.17\linewidth}@{\hspace{0.03\linewidth}}p{0.80\linewidth}@{}}
      \textbf{Standard} & \raggedright #3 \tabularnewline
      \noalign{\smallskip\hrule\smallskip}
      \textbf{#2} & \raggedright #4 \tabularnewline
      \end{tabular}}}%
  \endgroup\par\smallskip}

\subsection{Two Roles of Training Trajectories}
\label{sec:setup}

A training student trajectory determines which reasoning contexts receive teacher supervision, thus directly determining what the student can learn and how it tends to reason. 
Through investigating the impact of these trajectories, we found two complementary, non-exhaustive roles: 
exposing potential errors and eliciting target behaviors. 

\paragraph{Exposing errors for supervision.}
One direct way a student-generated trajectory can support learning is by exposing errors for correction. 
First, when the student favors an erroneous token at a given prefix, 
OPD can provide a local corrective signal that shifts its preference toward a teacher's correct alternative. 
A further, often overlooked benefit is that erroneous trajectories provide \textbf{more opportunity for the student to learn to recognize and correct earlier mistakes in the context}.

Specifically, let $h_t=(x,\tau_{<t})$ denote the context at position $t$,
consisting of the problem input $x$ and the preceding response text
$\tau_{<t}$. OPD applies the token-level KL loss
\begin{equation}
  \ell_t=\KL\!\left(
    \student(\cdot\mid h_t)
    \,\|\,\teacher(\cdot\mid h_t)
  \right),
  \label{eq:sampler_objective}
\end{equation}
where $\student(\cdot\mid h_t)$ and $\teacher(\cdot\mid h_t)$
denote the next-token probability distributions of the student
and teacher models, respectively, conditioned on the prefix $h_t$.
For a fixed teacher distribution, the minimum over the student
probability simplex is attained when
\begin{equation}
  p_{\theta}^{\star}(\cdot\mid h_t)=\teacher(\cdot\mid h_t).
  \label{eq:token_correction_target}
\end{equation}
Hence, if the teacher assigns higher probability than the student to a correct token or a token that helps recognize an earlier error, OPD encourages the student to increase the probability of that token, providing a token-level learning signal for correcting errors exposed by the trajectory.

\paragraph{Reinforcing elicited behaviors.}
Another largely overlooked effect of trajectories on the student model
is that student trajectories elicited through intervention
and exhibiting a particular behavioral preference can reinforce
that preference in the student through OPD. 

Specifically, an added cue $C$ can elicit a behavior $X$, such as a concise derivation or a visual revisit. For a fixed starting context with the cue, let $b_\theta=P_\theta(X\mid C)$ and $b_T=P_T(X\mid C)$ denote the student and teacher probabilities that $X$ occurs. To compare their tendencies to exhibit $X$, we use the behavior-level divergence
$\mathcal L_X=\KL(\mathrm{Bern}(b_\theta)\|\mathrm{Bern}(b_T))$,
which is a lower bound on the full continuation KL under $C$.
We use $\mathcal L_X$ as the objective of a simplified model of
behavior transfer.

Suppose the standard probability of $X$ is a trainable baseline
$w_{\mathrm{base}}$, and the cue adds a trainable increment $w_C$:
\begin{equation}
\begin{aligned}
 P_\theta(X\mid\neg C)&=w_{\mathrm{base}},\\
 P_\theta(X\mid C)&=w_{\mathrm{base}}+w_C .
\end{aligned}
\label{eq:shared_behavior}
\end{equation}
The prompted prediction thus depends on the baseline. When the prompted
teacher assigns $X$ higher probability than the student does ($0<b_\theta<b_T<1$),
\begin{equation}
  \frac{\partial\mathcal L_X}{\partial w_{\mathrm{base}}}
  =\log\frac{b_\theta(1-b_T)}{b_T(1-b_\theta)}<0.
  \label{eq:behavior_gradient}
\end{equation}
Under this shared-baseline parameterization, a gradient-descent step on $\mathcal L_X$ increases $w_{\mathrm{base}}$, thereby increasing the probability of $X$ even without the cue. 
This simplified model illustrates how supervision under a cue can strengthen the student's tendency to exhibit the same behavior without the cue.

These two mechanisms motivate our empirical analyses of error exposure and recovery in \cref{sec:teacher_sampling} and the transfer of cue-elicited behaviors in \cref{sec:prompt_sampling}.

\subsection{Design for Exposing Errors}
\label{sec:teacher_sampling}
\label{sec:dgs_mechanisms}
Disagreement-guided sampling (DGS) builds on the assumption that
the teacher provides more accurate next-token predictions than
the student. Under this assumption, tokens that the student
assigns substantially higher probability to than the teacher
does are more likely to reflect student errors. DGS increases
the sampling probabilities of these tokens to expose additional potential mistakes in the trajectory.

Specifically, at each prefix $h_t$, DGS adds a disagreement-based boost to the student's next-token logits. Let $z_\theta(v\mid h_t)$ denote the student
logit for token $v$. For tokens with $\student(v\mid h_t)\geq\alpha$, define the boost score: 
\begin{equation}
    g(v,h_t)=
  [\log\student(v\mid h_t)-\log\teacher(v\mid h_t)]_+,
\end{equation}
where $[u]_+=\max(u,0)$. Set $g(v,h_t)=0$ for all other tokens.
DGS then samples the next token from
\begin{equation}
  q_{\mathrm{DGS}}(\cdot\mid h_t)=\operatorname{softmax}\bigl(
    z_\theta(\cdot\mid h_t)+\beta g(\cdot,h_t)
  \bigr),
  \label{eq:dgs}
\end{equation}
where $\beta\geq 0$ controls the strength of the boost.
The threshold $\alpha$ restricts the boost to tokens that
already have sufficient probability under the student.

\paragraph{Does DGS expose more errors?}
We randomly sample 1,000 questions uniformly from the DAPO training set~\cite{yu2025dapo} and generate two rollouts per question using the same student model with either standard sampling or DGS. 
After semantic review using GPT-6.2-sol, we count 12,766 mistakes in DGS rollouts, compared with 10,496 under standard sampling. 
DGS therefore exposes 21.6\% more mistakes per question on average, providing more opportunities for corrective supervision.

\paragraph{Does DGS increase self-checking behavior?}

\label{sec:aterror}
\label{sec:aftererror}
We measure the self-check rate as the share of responses containing at least one cue such as \texttt{wait}, \texttt{check}, or \texttt{verify}, using the cue list in \cref{app:full_multimodal_behavior}. Pooling responses across all three benchmarks, the rate rises from 68.5\% under standard OPD to 71.4\% under DGS (\cref{fig:behavior_cases}a).
In the case below, both responses initially make a multiplication error. The standard response retains it, while the DGS-trained student rechecks the product and reaches the correct answer.

\casecompare{\textbf{Same question.} Increase the greatest common factor
of 6432 and 132 by 11.}{DGS}{%
``since \caseerror{$132\times48=6432$}'' [\ldots]
``remainder = 0.'' [\ldots] ``the GCF is \caseerror{132}.''
[\ldots] \caseerror{$132+11=143$}
}{%
\caseerror{$6432=132\times48+0$} [\ldots]
\casecheck{Wait} [\ldots] \casecheck{Let me check:}
[\ldots] \caserevise{$132\times48=6336$} [\ldots]
``So remainder is \caserevise{96}.'' [\ldots]
``So GCF = \caserevise{12}'' [\ldots] \caserevise{$12+11=23$}}

Here, red marks the initial error, amber the reconsideration, and green the
correct reasoning. Excerpts follow their original order, with omissions
marked by [\ldots].

\subsection{Design for Reinforcing elicited behaviors}
\label{sec:prompt_sampling}
We consider two ways to elicit behaviors in student trajectories through OPD. The first adds an instruction to the prompt before generation. The second directly modifies an ongoing trajectory. We illustrate these approaches with Concise and Visual Recall, respectively.

\paragraph{Visual Recall.}
\label{sec:intervention_sampling}
During long reasoning trajectories, VLMs may lose track of relevant visual information and problem conditions~\cite{yuan2025date,yuan2026watchweave}. This motivates our Visual Recall, which encourages the student to revisit relevant image information during reasoning.

To construct such a revisiting trajectory, we first sample a pilot rollout and retain its prefix \(\tau_{<k}\) at an eligible sentence boundary closest to the response midpoint. We then append a fixed recall cue \(c_{\mathrm{recall}}\) and regenerate the continuation,
\begin{equation}
    \begin{aligned}
\widetilde{\tau}
&=\tau_{<k}\oplus c_{\mathrm{recall}}
  \oplus\tau_{\mathrm{cont}},\\
\tau_{\mathrm{cont}}
&\sim\student\!\left(
  \cdot\mid x,I,\tau_{<k}\oplus c_{\mathrm{recall}}
\right).
\end{aligned}
\end{equation}

Here, \(x\) and \(I\) denote the original question and image, respectively, and \(\oplus\) denotes concatenation. The inserted cue is masked from the loss, while student-generated tokens receive the usual OPD supervision. Evaluation omits the cue to test whether the student retains the visual-revisit behavior.

The share of responses containing an image-reference phrase rises from 70.4\% under standard OPD to 74.3\% under Visual Recall, averaging the three full benchmarks equally (\cref{fig:behavior_cases}b and \cref{tab:full_multimodal_visual_revisits}).

\begin{figure*}[t]
\centering
\includegraphics[width=\textwidth,trim=0 40bp 0 75bp,clip]{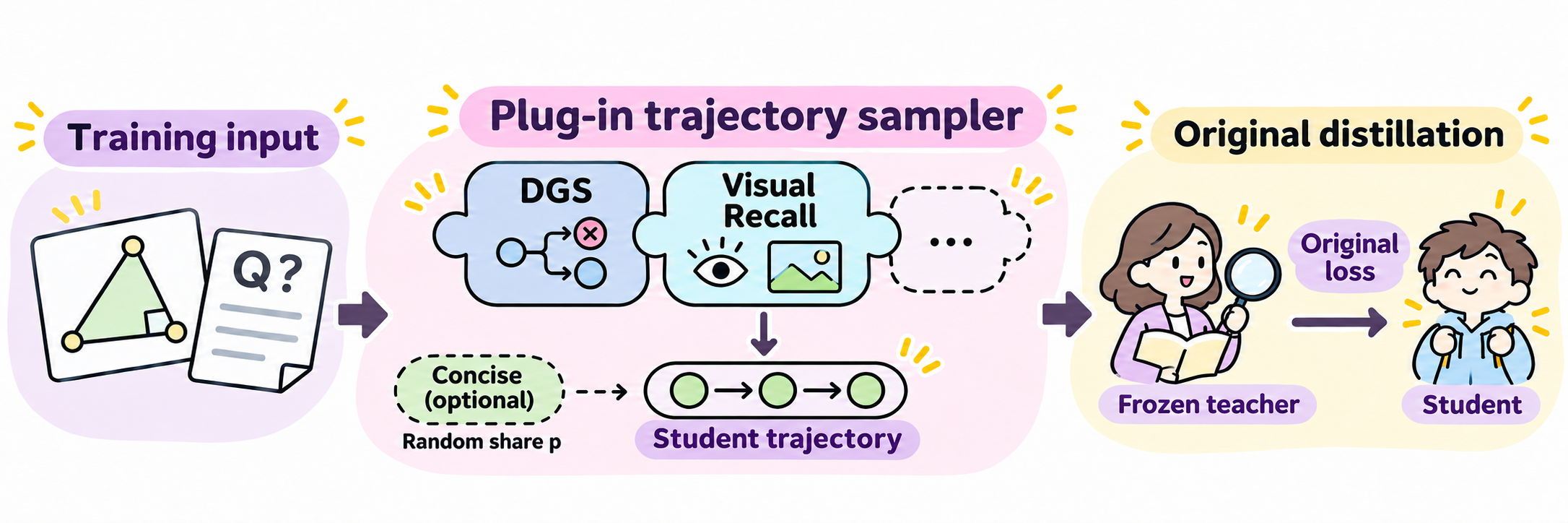}
\caption{\textbf{RollCraft plugs sampling modules into the original distillation process.}
Add-on modules such as DGS and Visual Recall can be used individually or in combination under different OPD losses to encourage targeted student behaviors. The teacher and chosen loss supervise the resulting trajectories. When enabled, Concise sampling is selected with probability $p$.}


\label{fig:method}
\end{figure*}

The example below illustrates this behavior.
In the rectangle problem (\cref{fig:behavior_cases}b), Standard uses the
wrong length $DE=2$\,cm and answers 4\,cm. The recall-trained student
also temporarily misreads this side, then rechecks the figure and uses
$DE=AB=3$\,cm to correctly obtain $CD=5$\,cm.
\par\vspace{-4pt}
\casecompare{\textbf{Same question.} Find $CD$ in the diagram in
\cref{fig:behavior_cases}b.}{Visual Recall}{%
``ED = \caseerror{2 cm}'' [\ldots]
``CD = CE + ED = \caseerror{2 + 2 = 4 cm}.''
}{%
``segment DE is labeled as \caseerror{2 cm}.'' [\ldots]
``\casecheck{Wait}, \casecheck{let's look carefully} at the figure.''
[\ldots] ``\caserevise{DE = AB = 3 cm}'' [\ldots]
``CD = DE + EC = \caserevise{3 + 2 = 5 cm}.''}
\par\vspace{-2pt}

\paragraph{Concise.}
Long reasoning traces increase inference cost, and excessive reasoning may be counterproductive on simple tasks. We therefore introduce Concise sampling to encourage essential derivations with brief explanations while reducing redundant restatements. During training, we append a conciseness instruction \(c_{\mathrm{concise}}\) to the original question \(x\) and sample the student trajectory as
\begin{equation}
    x_{\mathrm{concise}}=x\oplus c_{\mathrm{concise}},
    \qquad
    \tau\sim\student(\cdot\mid x_{\mathrm{concise}}).
\end{equation}
Here, \(\oplus\) denotes concatenation. The instruction asks the student to retain essential equations and explain them briefly without repeating the same reasoning. At evaluation time, we use the original question \(x\) to test whether the student retains this concise behavior.

Across the three full benchmarks, averaging each benchmark equally, mean response length falls from 1,384 to 1,159 tokens with Concise training (\cref{fig:behavior_cases}c and \cref{tab:full_multimodal_concise_length}). The example below illustrates concise reasoning. In the projection problem, both students correctly scale an 8\,cm edge to 20\,cm. The standard student repeats the explanation, while the Concise student applies the ratio directly without repeating the justification.

\casecompare{\textbf{Same question.} Find the projected length in
\cref{fig:behavior_cases}c.}{Concise}{%
``The key concept here is \caseword{similarity of triangles}'' [\ldots]
``Since the \caseword{triangles are similar}, the ratio of corresponding sides''
[\ldots] ``$8/a'=2/5$'' [\ldots] ``20 cm.''
}{%
``the ratio of corresponding lengths in similar figures'' [\ldots]
\caserevise{$8.0\times(5.0/2.0)=8.0\times2.5=20.0$}}

\section{Methodology}
\label{sec:method}

Building on \cref{sec:analysis}, we propose \textbf{RollCraft}, a
plug-and-play framework for shaping student responses during training
(\cref{fig:method}). 
First, we introduce a \emph{sampler}, which modifies student rollouts through 
prompting, cue insertion, or next-token probability adjustment to produce the trajectories supervised in OPD.
For each training batch $B$, we generate fresh rollouts using the
current student $\student$. For question $x_i$ (and any image),
sampler $a_i$ produces $\tau_i$ with teacher $\teacher$:
\begin{equation}
  \tau_i = \mathsf{Sampler}_{a_i}(x_i;\student,\teacher).
  \label{eq:rollout_sampler}
\end{equation}

Let $\boldsymbol a=(a_i)_{i=1}^{|B|}$ collect the sampler choices.
We call the original distillation method the host and apply its
loss $\mathcal L_{\mathrm{host}}$ to these newly sampled trajectories:
\begin{equation}
  \mathcal L_{\boldsymbol a}(B) = \mathcal L_{\mathrm{host}}\!\left(
    B;(\tau_i)_{i=1}^{|B|}\right).
  \label{eq:trajectory_plugin}
\end{equation}
At each supervised position,
the teacher supplies a next-token target from the same response prefix
used by the student. The host retains its target construction, loss,
and auxiliary terms and the update changes only the student.

\setcounter{dbltopnumber}{2}
\begin{table*}[t]
\centering
\caption{\textbf{Multimodal OPD with RollCraft.} Models are trained on Geometry3K for one epoch. RollCraft combines DGS and Visual Recall. Avg@4 averages scores from four sampled answers per question. Results are averaged over three training seeds.}
\label{tab:visual}
\small
\setlength{\tabcolsep}{3.2pt}
\renewcommand{\arraystretch}{1.10}
\begin{tabular*}{\textwidth}{@{\extracolsep{\fill}}lrrrr@{}}
\toprule
Method & \multicolumn{4}{c}{Avg@4 (\%, $\uparrow$)}\\
\cmidrule(l){2-5}
 & WeMath & MathVerse & MMK12-Math & Avg.\\
\midrule
Vanilla OPD (FKL) & \poolsd{35.28}{0.33} & \poolsd{30.11}{0.21} & \poolsd{48.35}{0.23} & \poolsd{37.91}{0.19}\\
\quad w/ RollCraft & \poolsd{36.72}{0.69} & \poolsd{30.59}{0.20} & \poolsd{48.88}{0.59} & \poolsd{38.73}{0.48}\\
\addlinespace[5pt]
GKD (RKL) & \poolsd{38.58}{2.28} & \poolsd{32.48}{0.97} & \poolsd{52.53}{1.43} & \poolsd{41.20}{1.47}\\
\quad w/ RollCraft & \poolsd{40.70}{0.07} & \poolsd{33.68}{0.06} & \poolsd{53.92}{0.90} & \poolsd{42.77}{0.31}\\
\addlinespace[5pt]
VA-OPD~\cite{liu2026vaopd} & \poolsd{38.67}{0.48} & \poolsd{31.93}{0.40} & \poolsd{50.83}{1.00} & \poolsd{40.48}{0.27}\\
\quad w/ RollCraft & \poolsd{39.44}{0.48} & \poolsd{32.76}{0.47} & \poolsd{53.22}{0.90} & \poolsd{41.80}{0.50}\\
\bottomrule
\end{tabular*}
\end{table*}

\begin{table*}[t]
\centering
\caption{\textbf{Text OPD with RollCraft.} Models are trained on DAPO for one epoch. RollCraft combines DGS and Context Recall. Avg@8 averages scores from eight sampled answers per question. Results are averaged over three training seeds.}
\label{tab:text}
\small
\setlength{\tabcolsep}{3.2pt}
\renewcommand{\arraystretch}{1.10}
\begin{tabular*}{\textwidth}{@{\extracolsep{\fill}}lrrrrrr@{}}
\toprule
Method & \multicolumn{6}{c}{Avg@8 (\%, $\uparrow$)}\\
\cmidrule(l){2-7}
 & AIME24 & AIME25 & AMC23 & MATH500 & Olympiad & Avg.\\
\midrule
Vanilla OPD (FKL) & \poolsd{12.22}{1.20} & \poolsd{15.14}{0.48} & \poolsd{51.82}{1.13} & \poolsd{75.73}{0.51} & \poolsd{42.19}{0.07} & \poolsd{39.42}{0.40}\\
\quad w/ RollCraft & \poolsd{13.19}{1.58} & \poolsd{16.67}{2.60} & \poolsd{53.65}{0.90} & \poolsd{76.46}{0.63} & \poolsd{42.43}{0.26} & \poolsd{40.48}{0.24}\\
\addlinespace[5pt]
GKD (RKL) & \poolsd{14.86}{0.24} & \poolsd{14.31}{0.64} & \poolsd{52.21}{1.48} & \poolsd{76.13}{0.43} & \poolsd{42.79}{0.22} & \poolsd{40.06}{0.29}\\
\quad w/ RollCraft & \poolsd{15.69}{1.27} & \poolsd{15.56}{1.05} & \poolsd{53.65}{1.48} & \poolsd{76.33}{0.33} & \poolsd{42.88}{0.50} & \poolsd{40.82}{0.05}\\
\bottomrule
\end{tabular*}
\end{table*}

\paragraph{Samplers for reasoning quality.}
These samplers aim to improve reasoning by creating opportunities
to examine mistakes and revisit relevant evidence~\cite{pan2026streamweave}.
DGS exposes potential errors through teacher-student disagreement
(\cref{sec:teacher_sampling}), while Visual Recall prompts the student
to revisit relevant image conditions (\cref{sec:intervention_sampling}).
Context Recall adapts Visual Recall to text-only reasoning by replacing
the image cue with a reminder to review the question text.
In On-Policy Self-Distillation (OPSD), we use DGS alone. Visual Recall is motivated by transferring stronger behavioral guidance from the teacher (\cref{sec:setup}), whereas OPSD uses a frozen copy of the initial student as its teacher. In OPD, we pair DGS with Visual Recall for multimodal inputs and Context Recall for text inputs to enhance reasoning quality.

\paragraph{Samplers for reasoning efficiency.}
These samplers aim to reduce unnecessary reasoning tokens and improve model efficiency~\cite{yuan2026unicomp}. 
Concise sampling prompts the student to retain only the essential derivation (\cref{sec:prompt_sampling}).
Samplers can be chosen or combined according to the desired balance
between reasoning quality and output efficiency. 

\section{Experiments}
\label{sec:experiments}

\begin{table*}[t]
\centering
\caption{\textbf{Multimodal OPSD with RollCraft.} Models are trained on Geometry3K for one epoch, with RollCraft using DGS alone. Avg@4 evaluation and generation budgets follow \cref{tab:visual}. Results are averaged over three training seeds.}
\label{tab:visual_opsd}
\small
\setlength{\tabcolsep}{3.2pt}
\renewcommand{\arraystretch}{1.10}
\begin{tabular*}{\textwidth}{@{\extracolsep{\fill}}lrrrr@{}}
\toprule
Method & \multicolumn{4}{c}{Avg@4 (\%, $\uparrow$)}\\
\cmidrule(l){2-5}
 & WeMath & MathVerse & MMK12-Math & Avg.\\
\midrule
OPSD (FKL) & \poolsd{37.44}{0.34} & \poolsd{31.42}{0.33} & \poolsd{52.30}{0.13} & \poolsd{40.39}{0.04}\\
\quad w/ RollCraft & \poolsd{38.37}{0.70} & \poolsd{31.44}{0.18} & \poolsd{53.23}{0.16} & \poolsd{41.01}{0.17}\\
\addlinespace[5pt]
OPSD (RKL) & \poolsd{38.34}{0.21} & \poolsd{31.84}{0.36} & \poolsd{52.30}{0.18} & \poolsd{40.83}{0.07}\\
\quad w/ RollCraft & \poolsd{39.08}{1.13} & \poolsd{32.09}{0.47} & \poolsd{53.17}{0.48} & \poolsd{41.44}{0.58}\\
\bottomrule
\end{tabular*}
\end{table*}

\begin{table*}[t]
\centering
\caption{\textbf{Text OPSD with RollCraft.} RollCraft uses DGS alone. Avg@8 evaluation on Common5 and generation budgets follow \cref{tab:text}. Results are averaged over three training seeds.}
\label{tab:text_opsd}
\small
\setlength{\tabcolsep}{3.2pt}
\renewcommand{\arraystretch}{1.10}
\begin{tabular*}{\textwidth}{@{\extracolsep{\fill}}lrrrrrr@{}}
\toprule
Method & \multicolumn{6}{c}{Avg@8 (\%, $\uparrow$)}\\
\cmidrule(l){2-7}
 & AIME24 & AIME25 & AMC23 & MATH500 & Olympiad & Avg.\\
\midrule
OPSD (FKL) & \poolsd{11.94}{1.20} & \poolsd{11.67}{0.72} & \poolsd{51.30}{1.97} & \poolsd{74.83}{0.39} & \poolsd{40.23}{0.30} & \poolsd{37.99}{0.14}\\
\quad w/ RollCraft & \poolsd{12.92}{1.44} & \poolsd{12.36}{1.73} & \poolsd{51.30}{1.13} & \poolsd{75.79}{0.22} & \poolsd{40.39}{0.42} & \poolsd{38.55}{0.57}\\
\addlinespace[5pt]
OPSD (RKL) & \poolsd{11.67}{1.50} & \poolsd{12.78}{1.34} & \poolsd{49.22}{1.03} & \poolsd{75.03}{0.51} & \poolsd{40.19}{0.52} & \poolsd{37.77}{0.23}\\
\quad w/ RollCraft & \poolsd{12.50}{0.42} & \poolsd{12.92}{2.20} & \poolsd{51.69}{0.81} & \poolsd{75.57}{0.58} & \poolsd{40.78}{0.04} & \poolsd{38.69}{0.54}\\
\bottomrule
\end{tabular*}
\end{table*}

We evaluate RollCraft in multimodal and text reasoning with OPD and OPSD. We then isolate its sampling components and test the recipe with a larger OPD teacher.

\subsection{Experimental setup}
\label{Sec:Experimental setup}

\paragraph{Models and training.}
The main OPD experiments use Qwen3-VL-2B-Instruct as student and
Qwen3-VL-8B-Instruct as teacher~\cite{bai2025qwen3vl}. Multimodal runs
train on Geometry3K~\cite{lu2021intergps} for one epoch at a learning rate
of $2\times10^{-5}$. Text runs train on the processed full DAPO question
set~\cite{yu2025dapo} for one epoch at $5\times10^{-6}$. 
OPD uses Adam moments,  a frozen visual encoder and merger, 16-question batches,
and a 2,048-token training cap.
For OPSD~\cite{zhao2026opsd}, the teacher is a frozen copy
of the initial student that receives the reference answer during
training. Multimodal OPSD also uses Adam moments, 
with a learning rate of $2\times10^{-6}$.

\paragraph{Evaluation and selection.}
The multimodal benchmarks are WeMath~\cite{qiao2024wemath},
MathVerse~\cite{zhang2024mathverse}, and the math subset of
MMK12~\cite{meng2026mmeureka}. The Common5 text suite draws from
AIME~2024~\cite{maaamcaime}, AIME~2025~\cite{maaamcaime},
AMC~2023~\cite{maaamcaime}, MATH500~\cite{lightman2023verify}, and
OlympiadBench~\cite{he2024olympiadbench}. It retains 1,249 questions
after excluding DAPO training overlaps.

Evaluation uses ordinary prompts without reference answers. 
We draw four samples per multimodal question with a 2,048-token budget and eight per text question with a 4,096-token budget. 
Both allow up to 64 additional tokens if a final answer is missing (answer rescue). 
Avg@$K$ denotes the average score over $K$ sampled answers per question. 
Avg. reports the mean of the benchmark scores. 

\subsection{Main results}

RollCraft pairs DGS with Visual Recall for multimodal OPD and with
Context Recall for text OPD. The OPSD variant uses DGS alone. Tables
report means and sample standard deviations across training seeds. FKL and RKL denote forward and reverse KL.


\paragraph{OPD.}
RollCraft improves the reported average scores across multimodal and text OPD (\cref{tab:visual,tab:text}). Across the three multimodal seeds, the gains are 0.82 percentage points for Vanilla OPD, 1.57 for GKD~\cite{agarwal2024gkd}, and 1.32 for VA-OPD~\cite{liu2026vaopd}. GKD with RollCraft reaches 42.77\%, the highest multimodal average score among the 8B-teacher methods. On text OPD, the gains are 1.06 percentage points for Vanilla OPD and 0.76 for GKD. These results support rollout sampling for improving several distillation objectives in both modalities. All 19 benchmark-level OPD comparisons show positive mean gains. For text GKD, the gains are larger on AIME24, AIME25, and AMC23 than on others.

\paragraph{OPSD.}
RollCraft improves the mean OPSD scores in both modalities under both losses (\cref{tab:visual_opsd,tab:text_opsd}). With DGS alone, the
multimodal average score rises from 40.39\% to 41.01\% for FKL
and from 40.83\% to 41.44\% for RKL across three training seeds.
On Common5, FKL improves from 37.99\% to 38.55\% and RKL from 37.77\% to 38.69\%, gains of 0.56 and 0.92 percentage points, respectively. These show that RollCraft also benefits self-distillation.


\begin{figure*}[!t]
\centering
\begingroup
\color{draftink}\small
\setlength{\fboxsep}{3.5pt}
\setlength{\fboxrule}{0.45pt}
\newcommand{\casegap}{\textcolor{black!55}{[\ldots]}}
\newcommand{\stylecase}[3]{%
  \fcolorbox{black!16}{black!2}{%
    \parbox[t][0.905in][t]{\dimexpr\linewidth-2\fboxsep-2\fboxrule\relax}{%
      \raggedright\footnotesize\textbf{#1}\par\smallskip
      #2\par\vfill\textbf{Answer: #3}}}}
\newsavebox{\ablationTableBox}
\newsavebox{\ablationCasesBox}
\newsavebox{\ablationLeftBox}
\newlength{\ablationHeight}
\newlength{\ablationQuestionHeight}
\newlength{\ablationImageWidth}
\newsavebox{\ablationNativeImage}
\sbox{\ablationNativeImage}{\includegraphics{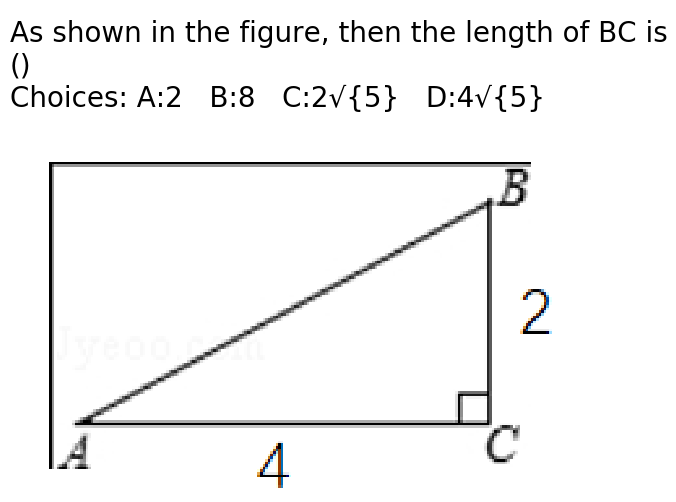}}
\newcommand{\ablationImageBand}[2]{%
  \edef\ablationTrim{\noexpand\includegraphics[width=\the\ablationImageWidth,clip,trim={%
    \the\dimexpr\wd\ablationNativeImage*6/676\relax\space
    \the\dimexpr\ht\ablationNativeImage*#1/502\relax\space
    \the\dimexpr\wd\ablationNativeImage*5/676\relax\space
    \the\dimexpr\ht\ablationNativeImage*#2/502\relax
  }]{figures/clm_inspired_20261110/native_questions/mathverse_844_triangle.png}}%
  \ablationTrim}
\begin{lrbox}{\ablationTableBox}
\begin{minipage}[t]{0.285\textwidth}
\vspace{0pt}\textbf{(a) Component ablation}\par\vskip1.5pt
\setlength{\tabcolsep}{2pt}
\renewcommand{\arraystretch}{1.0}
\begin{tabular*}{\linewidth}{@{\extracolsep{\fill}}lc@{}}
\toprule
Sampler & Avg@4 (\%) \\
\midrule
GKD (RKL)    & 41.20{\scriptsize\,$\pm$1.47} \\
\quad w/ DGS & 42.36{\scriptsize\,$\pm$0.24} \\
\quad w/ Visual Recall & 42.18{\scriptsize\,$\pm$0.88} \\
\quad w/ RollCraft & \textbf{42.77{\scriptsize\,$\pm$0.31}} \\
\bottomrule
\end{tabular*}
\end{minipage}
\end{lrbox}
\begin{lrbox}{\ablationCasesBox}
\begin{minipage}[t]{0.68\textwidth}
\vspace{0pt}\textbf{(b) Behavior on a matched question}\par\vskip2pt
{\footnotesize\casecheck{Self-check}\quad\caseword{\textbf{Image revisit}}}\par\smallskip
\begin{minipage}[t]{0.487\linewidth}
\stylecase{Ordinary}{%
\casegap\ We are to find the length of side AB \casegap\par\smallskip
The correct answer is C: $2\sqrt{5}$. \casegap}{C}
\end{minipage}\hfill
\begin{minipage}[t]{0.487\linewidth}
\stylecase{DGS}{%
\casegap\ \casecheck{Wait!} The question says ``then the length of BC is''\ \casegap\par\smallskip
But \casecheck{let me double-check} the question. \casegap}{A}
\end{minipage}\par\vskip2pt
\begin{minipage}[t]{0.487\linewidth}
\stylecase{Visual Recall}{%
\casegap\ \caseword{\textbf{Looking at the diagram:}}\par\smallskip
\casegap\ BC is the vertical leg, labeled 2. \casegap\par\smallskip
\casegap\ the figure shows BC = 2. \casegap}{A}
\end{minipage}\hfill
\begin{minipage}[t]{0.487\linewidth}
\stylecase{RollCraft}{%
\casegap\ \casecheck{Wait, let me recheck:} \casegap\par\smallskip
\caseword{\textbf{Looking at the image again:}}\par
The label ``2''\ is positioned next to BC \casegap}{A}
\end{minipage}
\end{minipage}
\end{lrbox}
\setlength{\ablationHeight}{\dimexpr\ht\ablationCasesBox+\dp\ablationCasesBox\relax}
\setlength{\ablationQuestionHeight}{\dimexpr
  \ablationHeight-\ht\ablationTableBox-\dp\ablationTableBox-4.5pt-2\fboxsep-2\fboxrule\relax}
\sbox{\ablationLeftBox}{%
  \vbox to \ablationHeight{\offinterlineskip
    \hbox{\usebox{\ablationTableBox}}\vskip2pt\vfil
    \hbox{\fcolorbox{black!15}{black!3}{%
      \parbox[c][\ablationQuestionHeight][s]{\dimexpr\wd\ablationTableBox-2\fboxsep-2\fboxrule\relax}{%
        \footnotesize\textbf{Same visual question}\par\vfill
        \setlength{\ablationImageWidth}{\dimexpr(\ablationQuestionHeight-21.25pt)*665/440\relax}%
        \ifdim\ablationImageWidth>0.98\linewidth
          \setlength{\ablationImageWidth}{0.98\linewidth}%
        \fi
        {\centering
         \vbox{\offinterlineskip
           \hbox{\ablationImageBand{384}{16}}%
           \hbox{\ablationImageBand{10}{154}}}\par}
        \vfill\textbf{Reference: A (2).}}}}%
    \kern0pt}}
\typeout{Figure 4 layout: left=\the\dimexpr\ht\ablationLeftBox+\dp\ablationLeftBox\relax;
  right=\the\ablationHeight}
\noindent
\raisebox{-\height}{\usebox{\ablationLeftBox}}\hfill
\raisebox{-\height}{\usebox{\ablationCasesBox}}\par
\endgroup
\caption{\textbf{Ablation and actual checking behavior.}
Left: Avg@4 over three seeds (mean and sample SD).
Right: matched response excerpts on the same question.
Amber marks self-checks; blue marks image revisits.}
\label{fig:rollcraft_ablation}
\end{figure*}

\subsection{Ablating DGS and Visual Recall}
\label{sec:rollcraft_ablation}

To isolate the two components, we compare ordinary sampling,
DGS alone, Visual Recall alone, and their combination under multimodal
GKD. All arms share the 8B teacher, 2B student, reverse-KL loss,
training data and update count. Fig.~\ref{fig:rollcraft_ablation} reports
Avg@4 across the WeMath, MathVerse and MMK12-Math over three matched seeds. 
The combination has the highest mean score, 42.77\% versus 41.20\% for ordinary training. 
The shared-question excerpts illustrate checking and revisiting regardless of correctness. 
Ordinary sampling solves for $AB$ rather than the requested $BC$.
DGS rechecks which segment the question asks for, Visual Recall reads $BC=2$ from the diagram, and RollCraft combines a self-check with an image revisit. All three modified samplers select the correct option A.



\subsection{Visual Recall increases attention to images}
\label{sec:visual_recall_attention}
We compare GKD trained with and without Visual Recall on full WeMath, MathVerse, and MMK12-Math, using the same inference prompts without a recall cue. For each generated token, we measure the fraction of attention assigned to image tokens, averaged over heads at four decoder depths (25\%, 50\%, 75\%, and 100\%).

\begin{figure}[!htbp]
\centering
\includegraphics[width=0.95\linewidth]{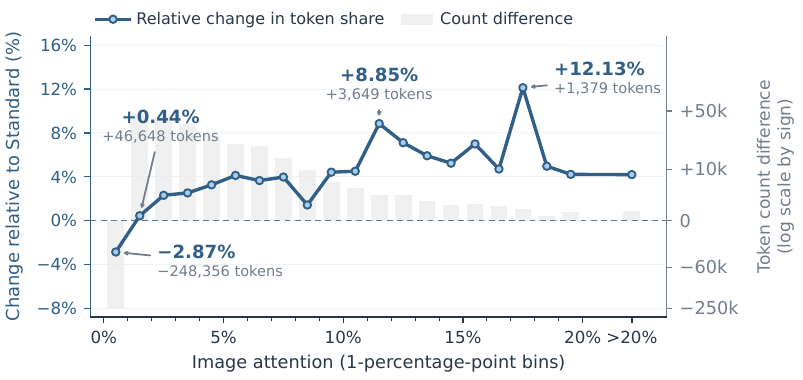}
\caption{\textbf{Visual Recall shifts token attention toward the image.} Results cover all three full multimodal benchmarks.}
\label{fig:visual_recall_attention}
\end{figure}

\cref{fig:visual_recall_attention} groups tokens into bins one percentage point wide. The line shows the relative change in each bin's token share from standard GKD, averaged equally across the three benchmarks. The bars show the corresponding token-count differences. Visual Recall reduces the share of tokens with less than 1\% image attention by 2.87\% and increases it in every higher bin. This shift toward greater image attention accompanies the accuracy gains in \cref{tab:mmk12_component_ablation}.

\subsection{Statistical significance across training seeds}
\label{app:paired_significance}
We compare multimodal GKD with and without RollCraft across seven matched training seeds. 
For each seed, we compute the difference in mean Avg@4 accuracy on full benchmarks. 
A two-sided paired $t$-test gives $p=0.007$, below the 0.01 significance threshold. The 95\% confidence interval for the mean paired difference is $[0.46, 1.95]$ percentage points, indicating a statistically significant improvement with our proposed RollCraft.



\subsection{Controlling length with Concise sampling}
\label{app:ocrbench_concise}
On OCRBench, we evaluate whether Concise training shortens responses even under the default evaluation prompt. 
For Concise training, we apply Concise prompting and training on the same dataset used in Table~\ref{tab:visual}. 
For comparison, we also include an inference-only baseline that evaluates the original GKD checkpoints from Table~\ref{tab:visual} with the Concise instruction appended at test time. 
In Table~\ref{tab:ocrbench_concise}, Concise-only training achieves similar accuracy to inference-only Concise prompting while producing shorter responses (144.0 vs. 169.3 tokens). 
To evaluate the effect of partial Concise supervision, we also combine the Concise and standard supervision, with weights of 80\% and 20\%, respectively. 
This weighted variant achieves the highest mean accuracy in the table (61.59\%), with a mean response length of 189.2 tokens, between those of Concise-only training and original GKD.

\begin{table}[!t]
\centering
\small
\begin{threeparttable}
\caption{Concise ablation on the OCRBench test set. Values are means $\pm$ sample standard deviations across three seeds.}
\label{tab:ocrbench_concise}
\setlength{\tabcolsep}{0pt}
\begin{tabular*}{1\linewidth}{@{\extracolsep{\fill}}lrr}
\toprule
Setting & Avg@4 (\%) & Tokens \\
\midrule
GKD (RKL) & \poolsd{60.48}{2.05} & \poolsd{197.8}{14.1} \\
\quad w/ Concise at inference & \poolsd{60.98}{1.45} & \poolsd{169.3}{18.7} \\
\quad w/ Weighted Concise at training & \poolsd{61.59}{0.76} & \poolsd{189.2}{20.6} \\
\quad w/ Concise at training  & \poolsd{61.17}{0.45} & \poolsd{144.0}{10.5} \\
\bottomrule
\end{tabular*}
\end{threeparttable}
\end{table}

\subsection{Scaling the OPD teacher}
\label{sec:teacher_scale}

The teacher scale comparison tests whether RollCraft's gains persist with a 32B teacher. 
It follows the same protocol as 8B GKD comparison in \cref{tab:visual}. 
As shown in \cref{tab:teacher_scale}, our RollCraft improves the average score from 42.16\% to 43.79\% (+1.63 percentage points), showing that the gain also holds in the 32B-teacher setting.

\begin{table}[!ht]
\centering
\caption{\textbf{Multimodal OPD with a 32B teacher.} Scores are means $\pm$ sample standard deviations across three seeds per method.}
\label{tab:teacher_scale}
\small
\setlength{\tabcolsep}{2.5pt}
\renewcommand{\arraystretch}{1.07}
\begin{tabular*}{\columnwidth}{@{\extracolsep{\fill}}lrrrr@{}}
\toprule
Method & WeMath & MathVerse & MMK12 & Avg. \\
\midrule
GKD & \poolsd{39.79}{0.36} & \poolsd{32.52}{0.30} & \poolsd{54.17}{0.79} & \poolsd{42.16}{0.35} \\
\quad w/ RollCraft & \poolsd{41.91}{0.62} & \poolsd{34.07}{0.44} & \poolsd{55.40}{0.71} & \poolsd{43.79}{0.40} \\
\bottomrule
\end{tabular*}
\end{table}
\section{Conclusion}
\label{sec:conclusion}

Our systematic study shows how actively shaping OPD trajectories changes
the behaviors students practice and the contexts available for corrective
supervision. Behaviors encouraged during training can persist under ordinary
prompts. RollCraft translates these insights into performance gains across
diverse settings. Its modular design accommodates new trajectory samplers
and integrates with different OPD supervision methods, opening opportunities
to improve reasoning quality and efficiency.
\par
{
    \raggedbottom
    \small
    \bibliographystyle{ieeenat_fullname}
    \bibliography{bib/main}
}


\appendix
\renewcommand{\thesection}{S\arabic{section}}
\setcounter{figure}{0}
\setcounter{table}{1} 
\renewcommand{\thefigure}{S\arabic{figure}}
\renewcommand{\thetable}{S\arabic{table}}
\twocolumn[{
  \centering
  \Large\bfseries Appendix\par
  \vspace{1em}
}]

\newcommand{\appendixsd}[2]{#1{\scriptsize\,$\pm$#2}}

\newcommand{\appendixprompt}[2][]{%
  \par\smallskip\noindent
  \begingroup
  \setlength{\fboxsep}{4pt}%
  \setlength{\fboxrule}{0.45pt}%
  \fcolorbox{black!16}{black!2}{%
    \parbox{\dimexpr\linewidth-2\fboxsep-2\fboxrule\relax}{%
      \raggedright\footnotesize
      \if\relax\detokenize{#1}\relax\else\textbf{#1}\par\smallskip\fi
      \ttfamily #2\par}}%
  \endgroup
  \par\smallskip
}

\section{Details of Experimental Settings}
\label{app:settings}
This section describes how we train and evaluate the models. Unless otherwise
specified, we train with seeds 0, 1, and 2 and use GKD (RKL) as the baseline
for our analyses. 

\paragraph{Configuration of DGS.}
We use $\alpha=0.5$ and $\beta=0.05$ for multimodal DGS, and $\alpha=0.1$ and $\beta=0.2$ for text DGS. 
Hyperparameters were tuned on an independent subset, which was excluded from all evaluations.

\paragraph{Optimization.}
We train for one epoch with an effective batch size of 16 questions.
We set the learning rate to $2\times10^{-5}$ for multimodal OPD,
$2\times10^{-6}$ for multimodal OPSD, and $5\times10^{-6}$ for text
OPD and OPSD. AdamW uses betas $(0.9,0.999)$ and weight decay $0.01$.
We clip the gradient norm at $1.0$ and update only the student's language model, keeping the visual encoder and merger frozen. 

\paragraph{Evaluation.}
For primary generation, we sample at temperature $1$ and top-$p=1$, with
four draws per multimodal question (2,048 tokens each) and eight per text
question (4,096 tokens each). If a draw reaches its limit without a complete
answer, \emph{answer rescue} greedily generates up to 64 more tokens from
the existing response, forcing a switch from reasoning to answer generation
with a direct-answer instruction and an inserted \texttt{<answer>} tag if
the answer has not started.
The default evaluation prompt omits the reference answer and uses the same
system message for open-ended and multiple-choice questions.
\appendixprompt[System prompt]{%
You are a helpful assistant. When the user asks a question, your response
must include two parts: first, the reasoning process enclosed in
\texttt{<think>...</think>} tags, then the final answer enclosed in
\texttt{<answer>...</answer>} tags. Please provide a clear, concise response
within \texttt{<answer> </answer>} tags that \mbox{directly addresses the question.}
}
We keep the question and images in their original order and append the
corresponding instruction based on different types of questions below to the user message.
\appendixprompt[Open-ended math]{%
Solve the problem carefully. Show your reasoning, then put only the final
mathematical answer inside exactly one \mbox{\texttt{<answer>...</answer>} tag.}
}
\appendixprompt[Multiple-choice questions]{%
Solve the problem carefully. Show your reasoning, then put only the correct
option letter inside exactly one \texttt{<answer>...</answer>} tag.
The content of this tag must be a single option letter,
\mbox{such as A, B, C, or D.}
}

\paragraph{Concise and Visual Recall.}
Concise adds its instruction before sampling a training rollout.
Visual Recall keeps the pilot rollout up to the eligible sentence boundary nearest its midpoint, then adds the cue and resamples the rest.
If the Midpoint sampler finds no eligible insertion point, it uses the complete original rollout for distillation.
\appendixprompt[Concise instruction]{%
Use a concise solution style: give only essential equations and brief
explanations, avoiding redundant restatements.
}
\appendixprompt[Visual Recall cue]{%
Let me briefly recall the visual conditions relevant to the remaining
steps, then continue the solution:
}

\section{Supplementary Experiments}
\subsection{Sensitivity to the DGS coefficients}
\label{app:dgs_coefficient_sensitivity}
We vary the student-probability threshold $\alpha$ and the disagreement boost strength $\beta$. We use the GKD (RKL) result of 41.20\% from \cref{tab:visual} as the common baseline. We evaluate on full WeMath, MathVerse, and MMK12-Math at Avg@4 with a 2,048-token budget and up to 64 tokens for answer rescue.

\begin{figure}[!t]
\centering
\includegraphics[width=\linewidth]{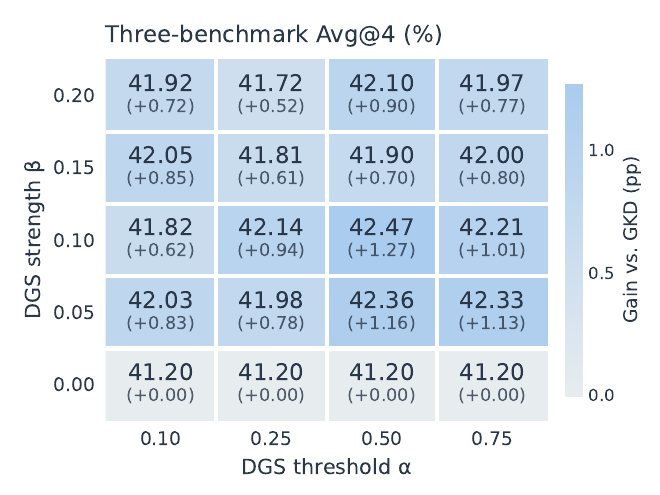}
\caption{DGS without Visual Recall. Each cell shows the three-benchmark
mean accuracy over three seeds and its gain over the 41.20\% GKD (RKL)
baseline in percentage points.}
\label{fig:dgs_coefficient_sensitivity_no_vr}
\end{figure}

DGS raises mean accuracy by 0.52--1.27 percentage points for $\beta>0$
in Figure~\ref{fig:dgs_coefficient_sensitivity_no_vr}.
In this figure, our DGS consistently improves accuracy, with the largest gains at lower $\beta$ and higher $\alpha$ on the right side of the plot. We therefore recommend configurations in this region.

\begin{table}[!t]
\centering
\caption{Component ablation on the full benchmarks (Avg@4, \%).
Values are means $\pm$ sample standard deviations across three training seeds.
Avg. weights the three benchmarks equally.}
\label{tab:mmk12_component_ablation}
\footnotesize
\setlength{\tabcolsep}{2pt}
\begin{tabular*}{\linewidth}{@{\extracolsep{\fill}}lrrrr@{}}
\toprule
Method & WeMath & MathVerse & MMK12-Math & Avg. \\
\midrule
GKD (RKL) & \appendixsd{38.58}{2.28} & \appendixsd{32.48}{0.97} & \appendixsd{52.53}{1.43} & \appendixsd{41.20}{1.47} \\
\enspace w/ DGS & \appendixsd{40.33}{1.11} & \appendixsd{33.23}{0.40} & \appendixsd{53.53}{0.78} & \appendixsd{42.36}{0.24} \\
\enspace w/ Visual Recall & \appendixsd{40.60}{1.00} & \appendixsd{33.26}{0.29} & \appendixsd{52.68}{1.52} & \appendixsd{42.18}{0.88} \\
\enspace w/ RollCraft & \appendixsd{40.70}{0.07} & \appendixsd{33.68}{0.06} & \appendixsd{53.92}{0.90} & \appendixsd{42.77}{0.31} \\
\bottomrule
\end{tabular*}
\end{table}

\begin{table*}[!t]
\centering
\caption{\textbf{Self-checking behavior after DGS training.}
Values are mean $\pm$ sample standard deviation across three seeds (\%). Self-check rate requires a matched cue.
Semantic rate requires a self-check identified by the judge.}
\label{tab:full_multimodal_behavior_cues_length}
\small
\setlength{\tabcolsep}{2.5pt}
\begin{tabular*}{\linewidth}{@{\extracolsep{\fill}}lrrrrrrrrr@{}}
\toprule
 & \multicolumn{3}{c}{WeMath} & \multicolumn{3}{c}{MathVerse} & \multicolumn{3}{c}{MMK12-Math} \\
\cmidrule(lr){2-4}\cmidrule(lr){5-7}\cmidrule(lr){8-10}
\footnotesize Method
  & \footnotesize Self-check rate & \footnotesize Cued Acc. & \footnotesize Semantic rate
  & \footnotesize Self-check rate & \footnotesize Cued Acc. & \footnotesize Semantic rate
  & \footnotesize Self-check rate & \footnotesize Cued Acc. & \footnotesize Semantic rate \\
\midrule
GKD (RKL)
  & \appendixsd{74.91}{3.22} & \appendixsd{51.08}{1.94} & \appendixsd{69.79}{3.24}
  & \appendixsd{63.29}{1.58} & \appendixsd{34.93}{0.87} & \appendixsd{62.05}{1.83}
  & \appendixsd{87.47}{2.30} & \appendixsd{49.37}{1.86} & \appendixsd{78.01}{0.89} \\
\quad w/ DGS
  & \appendixsd{79.37}{3.43} & \appendixsd{52.28}{0.93} & \appendixsd{\textbf{71.53}}{1.42}
  & \appendixsd{65.64}{2.30} & \appendixsd{35.80}{0.68} & \appendixsd{\textbf{62.91}}{2.34}
  & \appendixsd{88.39}{2.75} & \appendixsd{49.65}{1.49} & \appendixsd{\textbf{80.79}}{2.27} \\
\bottomrule
\end{tabular*}
\end{table*}

\begin{table*}[!t]
\centering
\caption{Image-reference rate and cued accuracy (\%). Image Reference is the mean rate of response containing the corresponding cues.}
\label{tab:full_multimodal_visual_revisits}
\small
\setlength{\tabcolsep}{2.5pt}
\begin{tabular*}{\linewidth}{@{\extracolsep{\fill}}lrrrrrr@{}}
\toprule
 & \multicolumn{2}{c}{WeMath} & \multicolumn{2}{c}{MathVerse} & \multicolumn{2}{c}{MMK12-Math} \\
\cmidrule(lr){2-3}\cmidrule(lr){4-5}\cmidrule(lr){6-7}
Method & Image Reference (\%) & Cued Acc. (\%) & Image Reference (\%) & Cued Acc. (\%) & Image Reference (\%) & Cued Acc. (\%) \\
\midrule
GKD (RKL) & \appendixsd{80.89}{1.42} & \appendixsd{53.09}{0.47} & \appendixsd{67.51}{1.95} & \appendixsd{32.56}{1.57} & \appendixsd{62.90}{0.26} & \appendixsd{48.44}{1.49} \\
\quad w/ Visual Recall & \appendixsd{85.17}{4.91} & \appendixsd{54.28}{1.18} & \appendixsd{72.53}{4.74} & \appendixsd{33.44}{0.30} & \appendixsd{65.33}{1.27} & \appendixsd{48.86}{0.62} \\
\bottomrule
\end{tabular*}
\end{table*}


\subsection{Multimodal component ablation}
\label{app:mmk12_component_ablation}
We supplemented a complete full ablation experiments here to demonstrate the effectiveness of each trajectory sampling methods used in our main experiments. 
As shown in Table~\ref{tab:mmk12_component_ablation}, in full benchmarks, each DGS and Visual Recall has their unique effect. 
When combining them together (\ie RollCraft), we get higher training gains.

\subsection{Behavior induced by each trajectory sampler}
\label{app:full_multimodal_behavior}
We evaluate the distinct model behaviors induced by different trajectory samplers across full evaluation benchmarks. For cued accuracy and image-reference rates, we report means $\pm$ sample standard deviations over three checkpoints for each method and benchmark.
To measure reasoning success when self-verification or visual recall occurs, we report cued accuracy, defined as the accuracy conditioned on responses that contain at least one matched behavioral cue (\ie, the proportion of cue-containing responses that yield correct final answer).

\paragraph{DGS.}
We compute the self-check rate as the share of responses containing at least one case-insensitive cue such as \emph{wait}, \emph{hold on}, \emph{reconsider}, \emph{rethink}, \emph{on second thought}, \emph{that's wrong}, \emph{that's incorrect}, \emph{that is wrong}, \emph{that is incorrect}, \emph{I made a mistake}, \emph{I was wrong}, \emph{check}, \emph{verify}, \emph{verification}, \emph{double-check}, \emph{recalculate}, and \emph{recompute}.
On all three benchmarks, DGS increases both the self-check rate and cued accuracy (\cref{tab:full_multimodal_behavior_cues_length}).
We compute both rates on the same responses from all three benchmarks.
We use \mbox{\texttt{deepseek-v4-flash}} to compute the semantic rate.
The judge counts a self-check only if it can quote an earlier claim and a later attempt to verify it.
The pooled semantic rate rises from 65.5\% to 66.8\% with DGS.
Both measures indicate that \textbf{DGS-trained students are more likely to revisit earlier reasoning steps, giving them more opportunities to catch mistakes before answering}.
This shift helps explain why DGS improves downstream accuracy across all three benchmarks in \cref{tab:mmk12_component_ablation}.

\begin{table}[!t]
\centering
\caption{Comparison of response length in tokens.}
\label{tab:full_multimodal_concise_length}
\small
\begin{tabular*}{\linewidth}{@{\extracolsep{\fill}}lrrr@{}}
\toprule
Method & WeMath & MathVerse & MMK12-Math \\
\midrule
GKD (RKL) & \appendixsd{1,307}{4} & \appendixsd{1,205}{11} & \appendixsd{1,639}{12} \\
\quad w/ Concise & \appendixsd{1,024}{81} & \appendixsd{952}{51} & \appendixsd{1,500}{39} \\
\bottomrule
\end{tabular*}
\end{table}

\begin{table}[!t]
\centering
\caption{Comparison of Visual Recall insertion timing. Avg@4 (\%) is reported as mean $\pm$ sample standard deviation over 3 seeds.}
\label{tab:visual_recall_timing}
\footnotesize
\setlength{\tabcolsep}{2pt}
\begin{tabular*}{\linewidth}{@{\extracolsep{\fill}}lrrrr@{}}
\toprule
Method & WeMath & MathVerse & MMK12-Math & Avg@4 \\
\midrule
GKD (RKL) & \appendixsd{38.58}{2.28} & \appendixsd{32.48}{0.97} & \appendixsd{52.53}{1.43} & \appendixsd{41.20}{1.47} \\
\quad w/ Midpoint & \appendixsd{40.60}{1.00} & \appendixsd{33.26}{0.29} & \appendixsd{52.68}{1.52} & \appendixsd{42.18}{0.88} \\
\quad w/ Random & \appendixsd{40.11}{0.80} & \appendixsd{33.21}{1.08} & \appendixsd{54.00}{0.66} & \appendixsd{42.44}{0.66} \\
\quad w/ KL trigger & \appendixsd{40.93}{0.87} & \appendixsd{33.30}{0.34} & \appendixsd{53.58}{0.32} & \appendixsd{42.60}{0.45} \\
\bottomrule
\end{tabular*}
\end{table}

\begin{table*}[!t]
\centering
\caption{\textbf{Combining RollCraft with trajectory-level OPD methods.}
The first three comparisons add Visual Recall alone. Ours combines DGS and
Visual Recall with GKD (\cref{tab:visual}). Values are mean $\pm$ sample
standard deviation across three runs. Avg. weights benchmarks equally.
$\Delta$ Avg. is the gain over the corresponding baseline in percentage points.}
\label{tab:trajectory_opd_visual_recall}
\small
\setlength{\tabcolsep}{3.2pt}
\renewcommand{\arraystretch}{1.10}
\begin{tabular*}{\textwidth}{@{\extracolsep{\fill}}lrrrrr@{}}
\toprule
 & \multicolumn{4}{c}{Avg@4 accuracy (\%)} & \\
\cmidrule(lr){2-5}
Method & WeMath & MathVerse & MMK12-Math & Avg. & $\Delta$ Avg. (pp) \\
\midrule
Relay-OPD & \appendixsd{37.37}{0.41} & \appendixsd{31.53}{0.10} & \appendixsd{51.22}{0.45} & \appendixsd{40.04}{0.09} & \textemdash \\
\quad w/ RollCraft & \appendixsd{37.67}{0.73} & \appendixsd{31.49}{0.28} & \appendixsd{52.38}{0.49} & \appendixsd{40.52}{0.33} & $+0.48$ \\
\addlinespace[4pt]
CoRD & \appendixsd{37.80}{0.46} & \appendixsd{31.96}{0.12} & \appendixsd{52.93}{0.35} & \appendixsd{40.90}{0.05} & \textemdash \\
\quad w/ RollCraft & \appendixsd{38.54}{0.77} & \appendixsd{32.49}{0.41} & \appendixsd{54.10}{0.43} & \appendixsd{41.71}{0.51} & $+0.81$ \\
\addlinespace[4pt]
NP-OPD & \appendixsd{37.92}{0.45} & \appendixsd{32.38}{0.27} & \appendixsd{53.18}{0.61} & \appendixsd{41.16}{0.12} & \textemdash \\
\quad w/ RollCraft & \appendixsd{38.61}{0.28} & \appendixsd{32.11}{0.13} & \appendixsd{\textbf{54.47}}{0.55} & \appendixsd{41.73}{0.12} & $+0.57$ \\
\addlinespace[4pt]
\textbf{Ours (GKD + RollCraft)} & \appendixsd{\textbf{40.70}}{0.07} & \appendixsd{\textbf{33.68}}{0.06} & \appendixsd{53.92}{0.90} & \appendixsd{\textbf{42.77}}{0.31} & \textemdash \\
\bottomrule
\end{tabular*}
\end{table*}

\paragraph{Visual Recall.}
We match case-insensitive cues including \emph{from the figure},
\emph{according to the diagram}, \emph{based on the image},
\emph{judging from the graph}, \emph{as shown in the figure},
\emph{look at the figure}, \emph{inspect the image},
\emph{refer to the chart}, \emph{the figure shows},
\emph{the graph indicates}, \emph{the image contains},
\emph{given the diagram showing}, \emph{in the figure},
\emph{on the chart}, and \emph{within the diagram} in each response, and calculate the rate of trajectories containing such cues as the "Image Reference". As shown in Table~\ref{tab:full_multimodal_visual_revisits}, models trained with Visual Recall exhibit more frequent visual recall behavior and achieve a higher success rate when doing so compared to standard training.

To further quantify visual grounding during generation, we replay each response and compute the image attention at each token position, defined as the fraction of attention mass assigned to image tokens, averaged over all attention heads and across four decoder depths (25\%, 50\%, 75\%, and 100\%). 

\begin{figure}[!htbp]
\centering
\includegraphics[width=\linewidth]{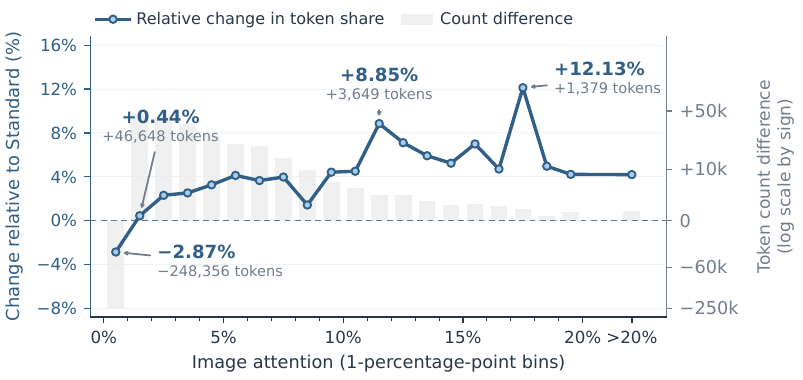}
\caption{Image attention across three full benchmarks.}
\label{fig:appendix_visual_recall_attention}
\end{figure}

Figure~\ref{fig:appendix_visual_recall_attention} groups tokens into 1\%-wide bins (with a final bin for $>20\%$), where the bars denote the difference in token count ($\text{Visual Recall} - \text{Standard}$) and the line denotes the relative percentage change in token share (macro-averaged equally across the three benchmarks). 
Overall, Visual Recall training lowers the token share in the lowest attention bin ($<1\%$) by 2.87\% and increases it across every higher bin. 
This shift toward stronger image attention accompanies the downstream accuracy gains in \cref{tab:mmk12_component_ablation}.

\paragraph{Concise.}
We report the token lengths across full multimodal benchmarks in Table~\ref{tab:full_multimodal_concise_length}. The results show that Concise training substantially reduces reasoning token length, thereby improving inference efficiency.

\subsection{Visual Recall insertion timing}
\label{app:visual_recall_timing}
We compare three ways to choose when to insert the Visual Recall cue. The default \textbf{Midpoint} policy inserts the cue at the eligible sentence boundary closest to the middle of an initial student response.
\begin{itemize}
    \item \textbf{Random.} Before generating the response, draw a target token position uniformly from the generation budget, leaving room for the cue and for the student to continue.
    \item \textbf{KL trigger.} Track student--teacher disagreement on the next token using KL divergence. Choose the first point in the initial response where recent disagreement rises noticeably above its earlier level.
\end{itemize}
Both alternatives look for the first eligible sentence boundary at or shortly after the target and before the final answer. If they find one, they insert the cue there.
In \cref{tab:visual_recall_timing}, Random and KL trigger have similar and even higher gains compared with Midpoint variant on average.

\subsection{Comparison with prior trajectory work}
\label{app:trajectory_method_complementarity}

Although our RollCraft and prior trajectory-level OPD methods all intervene during rollout generation, the goals are totally different.
Prior methods address gaps between the trajectories the student generates and the supervision the teacher can provide on them. 
\textbf{RollCraft instead starts from the behaviors we want the student to acquire.} 
It shapes training rollouts to give the student opportunities to check and recover from mistakes and to revisit visual evidence, while keeping the distillation objective fixed.

Relay-OPD hands generation to the teacher when the teacher signals a need to reconsider, and the student is likely to continue on its current path~\cite{xu2026relay}. DGS makes plausible student mistakes more likely to appear by upweighting likely student tokens whose probability is lower under the teacher. CoRD samples from a geometric mixture of the student and teacher policies to visit teacher-supported states the student rarely reaches on its own~\cite{chen2026cord}. Visual Recall targets a specific behavior by inserting a cue that asks the student to revisit the image. NP-OPD uses rollouts from a separate weaker policy to expose the student to teacher corrections on tokens favored by that policy~\cite{hwang2026npopd}. DGS draws its potential errors from the current student's own likely continuations.

To test whether Visual Recall complements different rollout strategies, we add it to some representative works, including Relay-OPD, CoRD, and NP-OPD on Geometry3K while preserving their distillation objectives and original sampling rules (\cref{tab:trajectory_opd_visual_recall}).





\section{Complete qualitative examples}
\label{app:complete_qualitative_examples}
Each pair shows complete responses to the same question and image,
matched by training seed and evaluation draw. We mark correct final answers in \textcolor{casereviseink}{\textbf{green}} and incorrect ones in
\textcolor{caseerrorink}{\textbf{red}}. Within a response,
\caseerror{red} marks an error, \casecheck{amber} a self-check,
\caseword{blue} a return to the image, and \caserevise{green} a corrected
or decisive step.

\onecolumn
\flushbottom
\newcommand{\appendixcaseanswer}[2]{\textcolor{#1}{\textbf{#2}}}
\noindent\begin{minipage}{\linewidth}

\subsection{DGS-only: Checking and revising a result}
DGS encourages the student to revisit earlier reasoning, giving it a chance to correct a local error before it propagates to the final answer. In the rotation example, the DGS-trained student catches a radius error before giving its answer. In the next example, it tests whether a larger square fits within the rectangle and verifies the side length before computing the area. Such recoveries help explain the downstream accuracy gains in \cref{tab:mmk12_component_ablation}.

\medskip
\noindent\textbf{Checking the rotation axis}\par\nobreak\smallskip
\noindent\begin{minipage}[t]{\dimexpr(\linewidth-\columnsep)/2\relax}\vspace{0pt}
\textbf{Question.} As shown in the diagram, a rectangle rotates around its 5cm side for one complete turn. The resulting solid figure has a height h = ( ) cm and a radius r = ( ) cm, and is a ( ).\par A. 3, 5, cone; B. 5, 3, cylinder; C. rectangular cuboid; D. 3, 5, cylinder; E. No correct answer
\end{minipage}\hfill
\begin{minipage}[t]{\dimexpr(\linewidth-\columnsep)/2\relax}\vspace{0pt}\centering
\includegraphics[width=\linewidth,height=2.6cm,keepaspectratio]{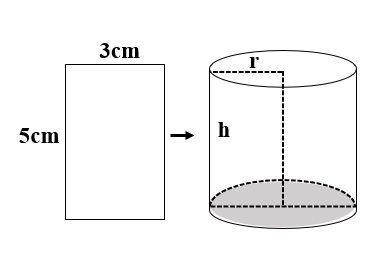}
\end{minipage}\par\smallskip
\begingroup
\setlength{\fboxsep}{5pt}\setlength{\fboxrule}{0.4pt}
\setlength{\smallskipamount}{1.5pt}
\noindent\begin{minipage}[t]{\dimexpr(\linewidth-\columnsep)/2\relax}\vspace{0pt}
\fcolorbox{black!20}{black!2}{%
\parbox[t]{\dimexpr\linewidth-2\fboxsep-2\fboxrule\relax}{%
\raggedright\footnotesize\textbf{GKD (RKL)} \hfill 287 tokens\par\smallskip
Let's analyze the problem carefully.
\par\smallskip
The diagram shows a rectangle with sides 3 cm and 5 cm. The rectangle is shown rotating around its 5 cm side. This rotation generates a solid figure.
\par\smallskip
When a rectangle rotates around one of its sides, the resulting solid is a cylinder.
\par\smallskip
The height (h) of the cylinder is equal to the length of the side around which the rectangle rotates. Since the rectangle is rotating around the 5 cm side, the height of the resulting cylinder is 5 cm.
\par\smallskip
The radius (r) of the cylinder is equal to the length of the other side of the rectangle, which is 3 cm.
\par\smallskip
Therefore, the resulting solid is a cylinder with height 5 cm and radius 3 cm.
\par\smallskip
Looking at the options:\par A. 3, 5, cone\enspace B. 5, 3, cylinder\enspace C. rectangular cuboid\enspace D. 3, 5, cylinder\enspace E. No correct answer
\par\smallskip
\caseerror{Option D matches our findings}: height = 5 cm, radius = 3 cm, and it is a cylinder.
\par\smallskip
Note: The problem says "one complete turn" and the rectangle is rotating around the 5 cm side. The rotation is 360 degrees (one complete turn), which produces a full cylindrical surface. So, the resulting solid is indeed a cylinder.
\par\smallskip
\appendixcaseanswer{caseerrorink}{Therefore, the correct answer is D.}
\par\smallskip
\appendixcaseanswer{caseerrorink}{\texttt{<answer>D</answer>}}
}}\end{minipage}\hfill
\begin{minipage}[t]{\dimexpr(\linewidth-\columnsep)/2\relax}\vspace{0pt}
\fcolorbox{casecheckink!40}{black!2}{%
\parbox[t]{\dimexpr\linewidth-2\fboxsep-2\fboxrule\relax}{%
\raggedright\footnotesize\textbf{DGS-only} \hfill 428 tokens\par\smallskip
We are given a diagram showing a rectangle of dimensions 3 cm by 5 cm transforming into a cylinder by rotating around its longer side (the 5 cm side).
\par\smallskip
The key point is that the rectangle rotates around its 5 cm side. This means that the 5 cm side becomes the height (h) of the cylinder, and the 3 cm side becomes the radius (r) of the cylinder's base.
\par\smallskip
Therefore:\par - The height h = 5 cm\par - The radius r = 3 cm
\par\smallskip
The resulting solid is a cylinder.
\par\smallskip
Looking at the answer choices:\par A. 3, 5, cone\enspace B. 5, 3, cylinder\enspace C. rectangular cuboid\enspace D. 3, 5, cylinder\enspace E. No correct answer
\par\smallskip
The correct choice is B: 5, 3, cylinder.
\par\smallskip
Note: The cylinder's dimensions are usually given as height and radius. The problem states that the rectangle rotates around its 5 cm side. The 5 cm side is the height, so h = 5 cm. The 3 cm side is the diameter of the base (since the rectangle's 3 cm side becomes the diameter of the circular base of the cylinder). Therefore, \caseerror{radius r = 3 cm / 2 = 1.5 cm}. \casecheck{But wait, the problem does not say} it's rotated around the 3 cm side. It says: "rotates around its 5 cm side".
\par\smallskip
Yes, option B says: 5, 3, cylinder. So height = 5 cm, radius = 3 cm, and the solid is a cylinder. This matches perfectly.
\par\smallskip
However, let me check again. The rectangle is 3 cm by 5 cm. If we rotate it around the 5 cm side (the longer side), then the base of the cylinder will be a circle with radius equal to the 3 cm side. So \caserevise{the radius r = 3 cm}. The height is 5 cm. So the solid is indeed a cylinder.
\par\smallskip
\appendixcaseanswer{casereviseink}{Therefore, the correct answer is B.}
\par\smallskip
\appendixcaseanswer{casereviseink}{\texttt{<answer>B</answer>}}
}}\end{minipage}
\endgroup\par

\end{minipage}\par
\medskip
\noindent\begin{minipage}{\linewidth}
\noindent\textbf{Checking the largest square that fits}\par\nobreak\smallskip
\noindent\begin{minipage}[t]{\dimexpr(\linewidth-\columnsep)/2\relax}\vspace{0pt}
\textbf{Question.} Given a rectangular sheet of paper (as shown in the diagram), if the largest possible square is cut from this sheet, the area of this square is (    ) square centimeters.\par A. 30; B. 70; C. 441; D. 900; E. No correct answer
\end{minipage}\hfill
\begin{minipage}[t]{\dimexpr(\linewidth-\columnsep)/2\relax}\vspace{0pt}\centering
\includegraphics[width=\linewidth,height=2.6cm,keepaspectratio]{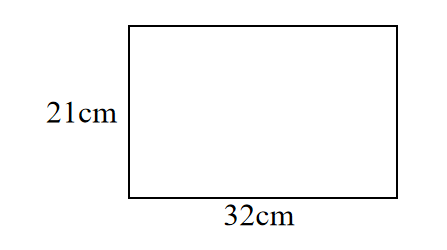}
\end{minipage}\par\smallskip
\begingroup
\setlength{\fboxsep}{5pt}\setlength{\fboxrule}{0.4pt}
\setlength{\smallskipamount}{1.5pt}
\noindent\begin{minipage}[t]{\dimexpr(\linewidth-\columnsep)/2\relax}\vspace{0pt}
\fcolorbox{black!20}{black!2}{%
\parbox[t]{\dimexpr\linewidth-2\fboxsep-2\fboxrule\relax}{%
\raggedright\footnotesize\textbf{GKD (RKL)} \hfill 413 tokens\par\smallskip
We are given a rectangular sheet of paper with dimensions 32 cm by 21 cm.
\par\smallskip
The problem asks: If the largest possible square is cut from this sheet, what is the area of this square?
\par\smallskip
\hrule height 0.3pt
\par\smallskip
\textbf{Step 1: Understand what is being asked.}
\par\smallskip
We are to find the \textbf{largest possible square} that can be cut from the rectangle.
\par\smallskip
This means we want to find the \textbf{largest side length} that is \caseerror{a common divisor of both dimensions (32 and 21)}. Because if we cut a square of side \ensuremath{s}, then \ensuremath{s} must divide both the length and the width, and we want the \textbf{maximum possible} such \ensuremath{s}.
\par\smallskip
\hrule height 0.3pt
\par\smallskip
\textbf{Step 2: Find the greatest common divisor (GCD) of 32 and 21.}
\par\smallskip
We can use the Euclidean algorithm:
\par\smallskip
- \ensuremath{32 \div 21 = 1} remainder \ensuremath{11}\par - \ensuremath{21 \div 11 = 1} remainder \ensuremath{10}\par - \ensuremath{11 \div 10 = 1} remainder \ensuremath{1}\par - \ensuremath{10 \div 1 = 10} remainder \ensuremath{0}
\par\smallskip
So, the GCD of 32 and 21 is \textbf{1}.
\par\smallskip
\hrule height 0.3pt
\par\smallskip
\textbf{Step 3: Interpret the result.}
\par\smallskip
Since the GCD is 1, the largest square that can be cut from the rectangle has side length 1 cm.
\par\smallskip
Therefore, the area of the square is:
\par\smallskip
\ensuremath{\displaystyle 1 \text{ cm} \times 1 \text{ cm} = 1 \text{ cm}^2}
\par\smallskip
\hrule height 0.3pt
\par\smallskip
\textbf{Step 4: Check the options.}
\par\smallskip
The options are:\par A. 30\par B. 70\par C. 441\par D. 900\par E. No correct answer
\par\smallskip
None of these options is 1. So, there is \textbf{no} correct answer among the choices.
\par\smallskip
\hrule height 0.3pt
\par\smallskip
\textbf{Final Answer:}
\par\smallskip
\appendixcaseanswer{caseerrorink}{\texttt{<answer>E</answer>}}
}}\end{minipage}\hfill
\begin{minipage}[t]{\dimexpr(\linewidth-\columnsep)/2\relax}\vspace{0pt}
\fcolorbox{casecheckink!40}{black!2}{%
\parbox[t]{\dimexpr\linewidth-2\fboxsep-2\fboxrule\relax}{%
\raggedright\footnotesize\textbf{DGS-only} \hfill 408 tokens\par\smallskip
We are given a rectangular sheet of paper with dimensions 32 cm by 21 cm.
\par\smallskip
The problem asks: If the largest possible square is cut from this sheet, what is the area of this square?
\par\smallskip
\hrule height 0.3pt
\par\smallskip
\textbf{Step 1: Understand what is being asked.}
\par\smallskip
We are to find the \textbf{largest possible square} that can be cut from the rectangle.
\par\smallskip
This means we want to find the \textbf{largest square} that fits entirely within the rectangle. The side length of this square will be the \textbf{shortest dimension} of the rectangle (since we want to fit the largest square).
\par\smallskip
But wait — we need to be careful.
\par\smallskip
In a rectangle, you can cut squares of different sizes. But to get the \textbf{largest possible square}, we should take the \textbf{smallest side} of the rectangle.
\par\smallskip
The dimensions of the rectangle are:
\par\smallskip
- 32 cm (length)\par - 21 cm (width)
\par\smallskip
The smallest side is 21 cm.
\par\smallskip
So, a square of side 21 cm can be cut from the rectangle.
\par\smallskip
\textbf{Step 2: Calculate the area of that square.}
\par\smallskip
Area = side² = 21² = 441 cm².
\par\smallskip
\casecheck{Let’s check if a larger square is possible.}
\par\smallskip
Could we cut a square larger than 21 cm?
\par\smallskip
If we try a square of 22 cm, it would require 22 cm in both length and width, but the rectangle only has 32 cm in length and 21 cm in width, so \caserevise{it’s impossible to fit a 22 cm by 22 cm square.}
\par\smallskip
Similarly, a square of 22 cm cannot be cut because we don’t have enough space in either dimension.
\par\smallskip
So, \caserevise{the maximum possible square that fits is of side 21 cm.}
\par\smallskip
\textbf{Step 3: Check the options.}
\par\smallskip
The area is 21² = 441 cm².
\par\smallskip
That matches option C.
\par\smallskip
\textbf{Step 4: Final Answer.}
\par\smallskip
\appendixcaseanswer{casereviseink}{\texttt{<answer>C</answer>}}
}}\end{minipage}
\endgroup\par

\end{minipage}\par\medskip
\noindent\begin{minipage}{\linewidth}

\subsection{Visual Recall: Returning to image details}
Visual Recall can improve answer accuracy by recovering the specific visual evidence needed for the next reasoning step. In the desk example, GKD reads the bottom book from the wrong desk. The Visual Recall-trained student checks Lucy's direction, identifies the desk she is approaching, and correctly reads the bottom book as green. Resolving this spatial relation grounds the answer in the correct object, illustrating how image revisits can contribute to the accuracy gains in \cref{tab:mmk12_component_ablation}.

\medskip
\noindent\textbf{Checking which desk is ahead}\par\nobreak\smallskip
\noindent\begin{minipage}[t]{\dimexpr(\linewidth-\columnsep)/2\relax}\vspace{0pt}
\textbf{Question.} As shown in the diagram, the color of the book at the bottom of the desk in front of Lucy is ( )\par A. Red; B. Green; C. Blue; D. Yellow; E. No correct answer
\end{minipage}\hfill
\begin{minipage}[t]{\dimexpr(\linewidth-\columnsep)/2\relax}\vspace{0pt}\centering
\includegraphics[width=\linewidth,height=2.6cm,keepaspectratio]{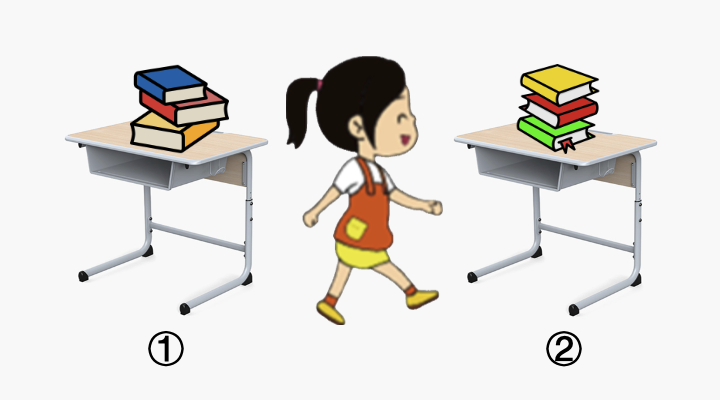}
\end{minipage}\par\smallskip
\begingroup
\setlength{\fboxsep}{5pt}\setlength{\fboxrule}{0.4pt}
\noindent\begin{minipage}[t]{\dimexpr(\linewidth-\columnsep)/2\relax}\vspace{0pt}
\fcolorbox{black!20}{black!2}{%
\parbox[t]{\dimexpr\linewidth-2\fboxsep-2\fboxrule\relax}{%
\raggedright\footnotesize\textbf{GKD (RKL)} \hfill 258 tokens\par\smallskip
Let's carefully analyze the image provided.
\par\smallskip
We are looking at two desks, labeled \textcircled{\scriptsize 1} and \textcircled{\scriptsize 2}, each with a stack of three books on top.
\par\smallskip
- Desk \textcircled{\scriptsize 1} (on the left): The books are stacked as follows:\par   - Top book: Blue\par   - Middle book: Red\par   - Bottom book: Yellow
\par\smallskip
- Desk \textcircled{\scriptsize 2} (on the right): The books are stacked as follows:\par   - Top book: Yellow\par   - Middle book: Green\par   - Bottom book: Red (Note: This might be a trick, as the order is different, but the question is about the bottom book, which is the one at the base of the stack.)
\par\smallskip
The question asks: "the color of the book at the bottom of the desk in front of Lucy is ( )"
\par\smallskip
\caseerror{The desk in front of Lucy is desk \textcircled{\scriptsize 1}}, which is on the left side of the image.
\par\smallskip
The bottom book on desk \textcircled{\scriptsize 1} is the yellow book.
\par\smallskip
Looking at the options:\par A. Red\par B. Green\par C. Blue\par D. Yellow\par E. No correct answer
\par\smallskip
The bottom book on desk \textcircled{\scriptsize 1} is yellow.
\par\smallskip
\appendixcaseanswer{caseerrorink}{Therefore, the correct answer is D. Yellow.}
\par\smallskip
\appendixcaseanswer{caseerrorink}{\texttt{<answer>D</answer>}}
}}\end{minipage}\hfill
\begin{minipage}[t]{\dimexpr(\linewidth-\columnsep)/2\relax}\vspace{0pt}
\fcolorbox{casewordink!40}{black!2}{%
\parbox[t]{\dimexpr\linewidth-2\fboxsep-2\fboxrule\relax}{%
\raggedright\footnotesize\textbf{Visual Recall} \hfill 446 tokens\par\smallskip
Let's carefully analyze the image provided.
\par\smallskip
We have two desks, labeled \textcircled{\scriptsize 1} and \textcircled{\scriptsize 2}, each with a stack of books on top.
\par\smallskip
Desk \textcircled{\scriptsize 1} (on the left):\par - The books are stacked in the following order from bottom to top: yellow, red, blue.\par - The book at the \textbf{bottom} is \textbf{yellow}.
\par\smallskip
Desk \textcircled{\scriptsize 2} (on the right):\par - The books are stacked in the following order from bottom to top: green, red, yellow.\par - The book at the \textbf{bottom} is \textbf{green}.
\par\smallskip
The question asks: "the color of the book at the bottom of the desk in front of Lucy is ( )".
\par\smallskip
In the image, the girl is walking between the two desks. This suggests that desk \textcircled{\scriptsize 1} is on the left, and desk \textcircled{\scriptsize 2} is on the right. The desk in front of Lucy would be the desk on her side, which appears to be desk \textcircled{\scriptsize 2}.
\par\smallskip
Wait — the diagram shows the girl is walking from the left desk (\textcircled{\scriptsize 1}) to the right desk (\textcircled{\scriptsize 2}). However, \caseword{looking closely at the image}, the desk on the left is labeled \textcircled{\scriptsize 1}, and the desk on the right is labeled \textcircled{\scriptsize 2}. The girl is in the middle, \caserevise{walking toward the right desk}. So, the desk in front of Lucy is \caserevise{the one on the right, which is desk \textcircled{\scriptsize 2}}.
\par\smallskip
Therefore, we need to find the color of the bottom book on desk \textcircled{\scriptsize 2}.
\par\smallskip
As we observed:\par - Desk \textcircled{\scriptsize 2} has a stack: \caserevise{green (bottom), red, yellow (top)}.\par - The book at the \textbf{bottom} is \textbf{green}.
\par\smallskip
So, the answer is B. Green.
\par\smallskip
\caseword{Let me double-check the diagram carefully.}
\par\smallskip
In desk \textcircled{\scriptsize 1}:\par - Bottom book: yellow.\par - In desk \textcircled{\scriptsize 2}:\par - Bottom book: green.
\par\smallskip
The question is about "the desk in front of Lucy" — this is likely desk \textcircled{\scriptsize 2}, since it's on the right side (next to the girl walking to it) and is the rightmost desk.
\par\smallskip
\appendixcaseanswer{casereviseink}{Therefore, the correct answer should be B. Green.}
\par\smallskip
\appendixcaseanswer{casereviseink}{\texttt{<answer>B</answer>}}
}}\end{minipage}
\endgroup\par

\end{minipage}\par\medskip
\noindent\begin{minipage}{\linewidth}
\noindent\textbf{Looking again to verify the circle count}\par\nobreak\smallskip
\noindent\begin{minipage}[t]{\dimexpr(\linewidth-\columnsep)/2\relax}\vspace{0pt}
\textbf{Question.} As shown in the diagram, which box contains three small circles?\par A. A; B. B; C. C; D. D; E. No correct answer
\end{minipage}\hfill
\begin{minipage}[t]{\dimexpr(\linewidth-\columnsep)/2\relax}\vspace{0pt}\centering
\includegraphics[width=\linewidth,height=3.6cm,keepaspectratio]{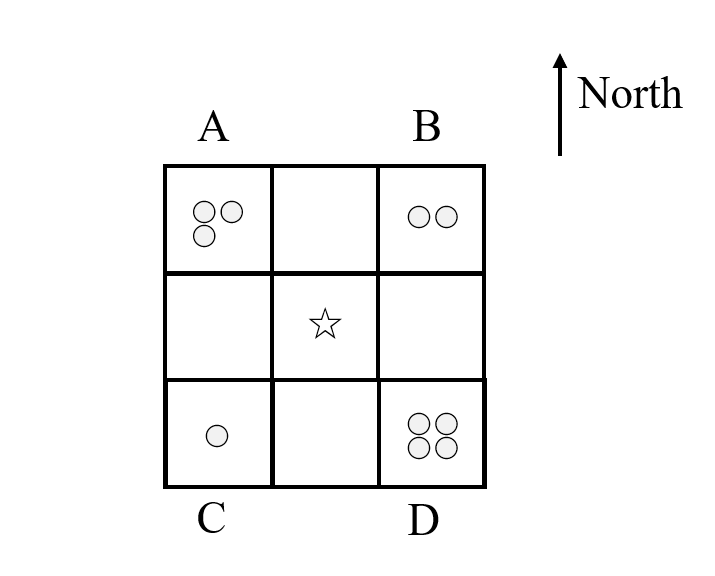}
\end{minipage}\par\smallskip
\begingroup
\setlength{\fboxsep}{5pt}\setlength{\fboxrule}{0.4pt}
\noindent\begin{minipage}[t]{\dimexpr(\linewidth-\columnsep)/2\relax}\vspace{0pt}
\fcolorbox{black!20}{black!2}{%
\parbox[t]{\dimexpr\linewidth-2\fboxsep-2\fboxrule\relax}{%
\raggedright\footnotesize\textbf{GKD (RKL)} \hfill 149 tokens\par\smallskip
Looking at the diagram:
\par\smallskip
- The grid is divided into 3 rows and 3 columns, making it a 3x3 grid.\par - The compass indicates that North is up.\par - We are to determine which box contains three small circles.
\par\smallskip
Let's examine each box:
\par\smallskip
- Box A (top-left): Contains 3 small circles \caseerror{(stacked vertically)}.\par - Box B (top-right): Contains 2 small circles.\par - Box C (bottom-left): Contains 1 small circle.\par - Box D (bottom-right): Contains 4 small circles (stacked vertically).
\par\smallskip
The question asks which box contains three small circles.
\par\smallskip
Only Box A has exactly three small circles.
\par\smallskip
\appendixcaseanswer{casereviseink}{Therefore, the correct answer is A.}
\par\smallskip
\appendixcaseanswer{casereviseink}{\texttt{<answer>A</answer>}}
}}\end{minipage}\hfill
\begin{minipage}[t]{\dimexpr(\linewidth-\columnsep)/2\relax}\vspace{0pt}
\fcolorbox{casewordink!40}{black!2}{%
\parbox[t]{\dimexpr\linewidth-2\fboxsep-2\fboxrule\relax}{%
\raggedright\footnotesize\textbf{Visual Recall} \hfill 292 tokens\par\smallskip
Looking at the diagram:
\par\smallskip
- The grid is divided into 3 rows and 3 columns, making it a 3x3 grid.\par - The compass indicates that North is up.\par - We are to determine which box contains three small circles.
\par\smallskip
Let's examine each box:
\par\smallskip
1. Box A (top-left):\par    - Contains 3 small circles (\caseerror{the top row has 3 circles} arranged in a 3x1 manner, but looking at the configuration, it shows 3 circles in the top-left cell).\par    - \caseword{Wait, looking more carefully:} Box A has 3 circles arranged in a \caserevise{3-circle cluster} in the top-left cell.
\par\smallskip
2. Box B (top-right):\par    - Contains 2 circles (two small circles side by side).
\par\smallskip
3. Box C (bottom-left):\par    - Contains 1 circle.
\par\smallskip
4. Box D (bottom-right):\par    - Contains 4 circles (a 2x2 cluster, or 4 circles arranged like a 2x2 grid).
\par\smallskip
So, looking for "three small circles", we have Box A with 3 circles, and Box D with 4 circles.
\par\smallskip
\caseword{Wait, let's re-examine Box A.} In the image, Box A is the top-left cell. \caserevise{It contains 3 circles.}
\par\smallskip
But Box D has 4 circles.
\par\smallskip
So only Box A contains exactly 3 small circles.
\par\smallskip
\appendixcaseanswer{casereviseink}{Hence, the correct answer is A.}
\par\smallskip
\appendixcaseanswer{casereviseink}{\texttt{<answer>A</answer>}}
}}\end{minipage}
\endgroup\par

\end{minipage}\par\medskip
\noindent\begin{minipage}{\linewidth}

\subsection{Concise-only: Keeping the decisive step}
Concise training improves inference efficiency by retaining the evidence and inference needed for a correct answer. In the triangle example, the right-angle mark at $B$ directly establishes that $AB$ and $BC$ are perpendicular. The Concise-trained student uses that inference to reach the same correct answer in 43 tokens, compared with 306 for GKD.

\medskip
\noindent\textbf{Keeping the decisive step}\par\nobreak\smallskip
\noindent\begin{minipage}[t]{\dimexpr(\linewidth-\columnsep)/2\relax}\vspace{0pt}
\textbf{Question.} In the right triangle ABC shown in the diagram, which two sides are perpendicular to each other?\par A. AB, BC; B. AP, BC; C. AC, BC; D. AB, AC; E. No correct answer
\end{minipage}\hfill
\begin{minipage}[t]{\dimexpr(\linewidth-\columnsep)/2\relax}\vspace{0pt}\centering
\includegraphics[width=\linewidth,height=2.6cm,keepaspectratio]{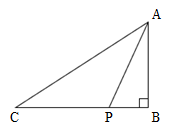}
\end{minipage}\par\smallskip
\begingroup
\setlength{\fboxsep}{5pt}\setlength{\fboxrule}{0.4pt}
\noindent\begin{minipage}[t]{\dimexpr(\linewidth-\columnsep)/2\relax}\vspace{0pt}
\fcolorbox{black!20}{black!2}{%
\parbox[t]{\dimexpr\linewidth-2\fboxsep-2\fboxrule\relax}{%
\raggedright\footnotesize\textbf{GKD (RKL)} \hfill 306 tokens\par\smallskip
We are given a right triangle ABC, with the right angle at B. This means that the two sides forming the right angle are AB and BC.
\par\smallskip
In a right triangle, the two sides that form the right angle are called the legs, and the side opposite the right angle is the hypotenuse.
\par\smallskip
Looking at the diagram:\par - Angle B is marked with a square, indicating it is 90 degrees.\par - Therefore, sides AB and BC are perpendicular to each other, as they form the right angle at B.
\par\smallskip
Now, let's check the options:
\par\smallskip
A. AB, BC \ensuremath{\rightarrow} These are the two sides that form the right angle at B. So, they are perpendicular to each other. This is correct.
\par\smallskip
B. AP, BC \ensuremath{\rightarrow} AP is a line segment from A to P, and BC is from B to C. These are not perpendicular in any obvious way and are not necessarily perpendicular. The diagram does not suggest that AP is perpendicular to BC.
\par\smallskip
C. AC, BC \ensuremath{\rightarrow} AC is the hypotenuse, BC is a leg. AC is not perpendicular to BC. In fact, AC is the hypotenuse and BC is one leg, forming a right angle at B, not at C.
\par\smallskip
D. AB, AC \ensuremath{\rightarrow} AB is the leg, AC is the hypotenuse. These are not perpendicular, as AC is opposite to B.
\par\smallskip
E. No correct answer \ensuremath{\rightarrow} This is incorrect, since A is correct.
\par\smallskip
\appendixcaseanswer{casereviseink}{Therefore, the correct answer is A.}
\par\smallskip
\appendixcaseanswer{casereviseink}{\texttt{<answer>A</answer>}}
}}\end{minipage}\hfill
\begin{minipage}[t]{\dimexpr(\linewidth-\columnsep)/2\relax}\vspace{0pt}
\fcolorbox{casereviseink!40}{black!2}{%
\parbox[t]{\dimexpr\linewidth-2\fboxsep-2\fboxrule\relax}{%
\raggedright\footnotesize\textbf{Concise-only} \hfill 43 tokens\par\smallskip
In the right triangle ABC, \caserevise{the right angle is at point B}.
\par\smallskip
Therefore, \caserevise{sides AB and BC are perpendicular} to each other.
\par\smallskip
\appendixcaseanswer{casereviseink}{The correct answer is A. AB, BC.}
\par\smallskip
\appendixcaseanswer{casereviseink}{\texttt{<answer>A</answer>}}
}}\end{minipage}
\endgroup\par

\end{minipage}\par\medskip
\noindent\begin{minipage}{\linewidth}
\noindent\textbf{Deriving the area of an inscribed square}\par\nobreak\smallskip
\noindent\begin{minipage}[t]{\dimexpr(\linewidth-\columnsep)/2\relax}\vspace{0pt}
\textbf{Question.} As shown in the diagram, draw the largest possible square inside a circle with a radius of 2 cm. The area of the square is ( ) square centimeters.\par A. 16; B. 4; C. 8; D. No correct answer
\end{minipage}\hfill
\begin{minipage}[t]{\dimexpr(\linewidth-\columnsep)/2\relax}\vspace{0pt}\centering
\includegraphics[width=\linewidth,height=2.6cm,keepaspectratio]{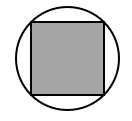}
\end{minipage}\par\smallskip
\begingroup
\setlength{\fboxsep}{5pt}\setlength{\fboxrule}{0.4pt}
\noindent\begin{minipage}[t]{\dimexpr(\linewidth-\columnsep)/2\relax}\vspace{0pt}
\fcolorbox{black!20}{black!2}{%
\parbox[t]{\dimexpr\linewidth-2\fboxsep-2\fboxrule\relax}{%
\raggedright\footnotesize\textbf{GKD (RKL)} \hfill 437 tokens\par\smallskip
We are given a circle with radius 2 cm, and we are to find the area of the largest possible square that can be inscribed in this circle.
\par\smallskip
\hrule height 0.3pt
\par\smallskip
\textbf{Step 1: Understand the geometric configuration}
\par\smallskip
When a square is inscribed in a circle, the diagonal of the square is equal to the diameter of the circle.
\par\smallskip
This is because:\par - The square's vertices lie on the circle.\par - The diagonal of the square connects two opposite vertices and passes through the center, forming a diameter of the circle.
\par\smallskip
\hrule height 0.3pt
\par\smallskip
\textbf{Step 2: Find the diameter of the circle}
\par\smallskip
The radius is given as 2 cm.
\par\smallskip
Diameter = 2 \ensuremath{\times} radius = 2 \ensuremath{\times} 2 = 4 cm.
\par\smallskip
So, the diagonal of the square is 4 cm.
\par\smallskip
\hrule height 0.3pt
\par\smallskip
\textbf{Step 3: Find the side length of the square}
\par\smallskip
Let the side length of the square be \ensuremath{ s }.
\par\smallskip
In a square, the diagonal \ensuremath{ d } is related to the side length by the formula:
\par\smallskip
\ensuremath{\displaystyle  d = s\sqrt{2} }
\par\smallskip
We know \ensuremath{ d = 4 } cm, so:
\par\smallskip
\ensuremath{\displaystyle  4 = s\sqrt{2} }
\par\smallskip
Solving for \ensuremath{ s }:
\par\smallskip
\ensuremath{\displaystyle  s = \frac{4}{\sqrt{2}} }
\par\smallskip
Rationalizing the denominator:
\par\smallskip
\ensuremath{\displaystyle  s = \frac{4}{\sqrt{2}} \cdot \frac{\sqrt{2}}{\sqrt{2}} = \frac{4\sqrt{2}}{2} = 2\sqrt{2} \text{ cm} }
\par\smallskip
\hrule height 0.3pt
\par\smallskip
\textbf{Step 4: Calculate the area of the square}
\par\smallskip
Area \ensuremath{ A = s^2 }
\par\smallskip
\ensuremath{\displaystyle  A = (2\sqrt{2})^2 = 4 \times 2 = 8 \text{ cm}^2 }
\par\smallskip
\hrule height 0.3pt
\par\smallskip
\textbf{Step 5: Match with the given options}
\par\smallskip
The answer is 8 square centimeters.
\par\smallskip
The options are:
\par\smallskip
A. 16\par B. 4\par C. 8\par D. No correct answer
\par\smallskip
\appendixcaseanswer{casereviseink}{Our calculated area is 8, which matches option C.}
\par\smallskip
\appendixcaseanswer{casereviseink}{\texttt{<answer>C</answer>}}
}}\end{minipage}\hfill
\begin{minipage}[t]{\dimexpr(\linewidth-\columnsep)/2\relax}\vspace{0pt}
\fcolorbox{casereviseink!40}{black!2}{%
\parbox[t]{\dimexpr\linewidth-2\fboxsep-2\fboxrule\relax}{%
\raggedright\footnotesize\textbf{Concise-only} \hfill 170 tokens\par\smallskip
The problem asks for the area of the largest possible square that can be inscribed in a circle of radius 2 cm.
\par\smallskip
First, understand that the largest square that can fit inside a circle is the one \caserevise{whose diagonal equals the diameter of the circle.}
\par\smallskip
- The diameter of the circle is twice the radius: 2 cm \ensuremath{\times} 2 = 4 cm.
\par\smallskip
- For a square with diagonal d, the side length s is given by s = d / \ensuremath{\sqrt{2}}.
\par\smallskip
- So, \caserevise{side length s = 4 / \ensuremath{\sqrt{2}} = 2\ensuremath{\sqrt{2}} cm.}
\par\smallskip
- \caserevise{Area of the square = s² = (2\ensuremath{\sqrt{2}})² = 4 \ensuremath{\times} 2 = 8 cm².}
\par\smallskip
Therefore, the area of the largest possible square is 8 square centimeters.
\par\smallskip
\appendixcaseanswer{casereviseink}{This matches option C.}
\par\smallskip
\appendixcaseanswer{casereviseink}{\texttt{<answer>C</answer>}}
}}\end{minipage}
\endgroup\par
\end{minipage}\par

\end{document}